\documentclass[10pt,twocolumn,letterpaper]{article}

 \usepackage[pagenumbers]{cvpr} 

\definecolor{cvprblue}{rgb}{0.21,0.49,0.74}
\usepackage[pagebackref,breaklinks,colorlinks,allcolors=cvprblue]{hyperref}
\usepackage{verbatim}
\usepackage{pdflscape}
\usepackage{cuted}

\def\confName{CVPR}
\def\confYear{2027}

\title{UnMix-SEM: \underline{Un}calibrated \underline{M}ulti-Detector Intr\underline{i}nsics E\underline{x}traction and Denoising in Single-\!View Scanning Electron Microscopy}

\author{
    \\[-20pt]
    \normalsize
    \begin{tabular}{ccc}
        {\large Marek Konečný} & {\large Martin Čadík} & {\large Tomáš Polášek} \\[-3pt]
        \normalfont\ttfamily\footnotesize ikonecny.m@fit.vut.cz &
        \normalfont\ttfamily\footnotesize cadik@fit.vut.cz &
        \normalfont\ttfamily\footnotesize ipolasek@fit.vut.cz \\[-1pt]
        \multicolumn{3}{c}{\normalfont Faculty of Information Technology, Brno University of Technology}
    \end{tabular}
}

\begin{document}
\maketitle

\begin{strip}
\centering
\vspace{-3em}
\includegraphics[width=\linewidth]{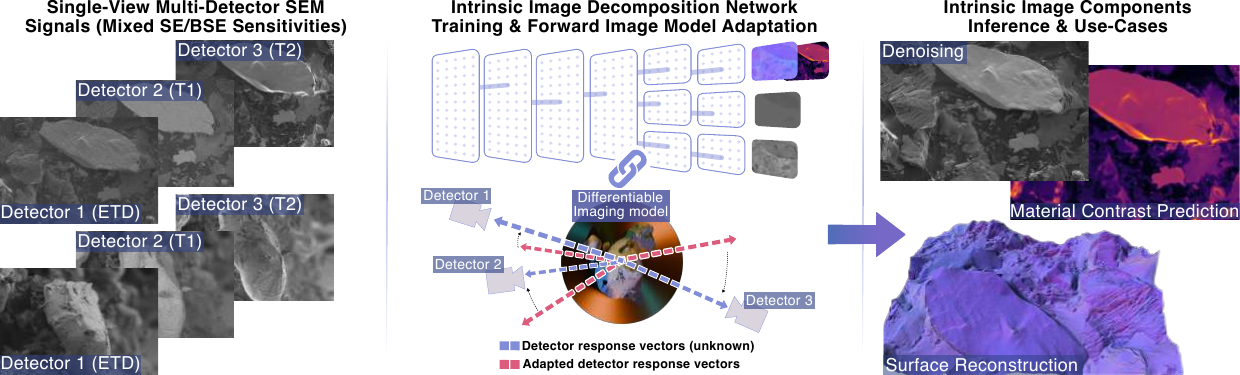}
\vspace{-1.7em}
\captionsetup{hypcap=false}
\captionof{figure}{\textbf{UnMix-SEM} decomposes single-view multi-detector SEM images from arbitrary detector types into intrinsic components via joint optimization of a decomposition network and a differentiable renderer, enabling surface analysis and denoising via re-synthesis.}
\captionsetup{hypcap=true}
\label{fig:teaser}
\vspace{-0.4em}
\end{strip}

\begin{abstract}
Extracting intrinsic image components, such as surface topography and material feature maps, enables downstream analysis and image manipulation. However, Scanning Electron Microscopy (SEM) captures 2D intensity distributions that entangle surface topography, material composition, and artifacts. Existing analytical methods struggle with shadowing and require rigid detector configurations, while deep learning approaches generalize poorly due to a lack of domain-specific data. We introduce \textbf{UnMix-SEM}, a generalized, data-driven method to decompose single-view, multi-detector SEM scans from arbitrary detector types into intrinsic components: surface normals, material contrast, and frequency-specific residuals. Our method couples a non-downsampling convolutional network with a differentiable SEM image model for predominantly self-supervised parameter adaptation without explicit calibration. Additionally, we introduce the \textbf{UnMix-SEM Dataset} comprising 168 real-world image triplets of varied inorganic specimens. On this dataset and via ground-truth synthesis, we demonstrate the effectiveness of our method for context-aware denoising. In our ablation study, we identify the most performant architecture, achieving a mean PSNR improvement of +13.3\,dB on inputs below 15\,dB. Code and dataset are available at \href{https://github.com/marek-konecny/unmix-sem}{github.com/marek-konecny/unmix-sem}.
\end{abstract}
\section{Introduction}
\label{sec:introduction}
\vspace{0.5em}

Scanning electron microscope (SEM) systems are typically equipped with multiple backscattered electron (BSE) and secondary electron (SE) detectors. Operating simultaneously, they generate perfectly coregistered multimodal image channels, which broadens both the detectable electron-energy range and the angular collection range \cite{article_smmltns_sem_imgng_tpgrph_clmcl_cntst, book_bgnnrs_guide_to_scnng_el_mcrscpy, book_sprngr_hndbk_of_mcrscpy}. Extracting intrinsic image components (IICs) from these channels, such as local surface orientation and material contrast, may enable downstream analysis \cite{intrinsicweather} or targeted image manipulation via forward re-synthesis through a forward image model \cite{intrinsicedit, intrinsicinsertion, neuralfieldsmeet}.

Historically, photometric stereo (PS) \cite{ps,slowko2013detector} has been the predominant method for SEM IIC extraction, relying on pixel-wise signal arithmetic across two or more BSE detectors to predict surface slope and material contrast \cite{book_bgnnrs_guide_to_scnng_el_mcrscpy, book_sprngr_hndbk_of_mcrscpy, ps, slowko2013detector}. However, PS is severely restricted by its reliance on specialized BSE-only setups as it assumes identical detector characteristics and geometric calibration \cite{book_phys_prncpls_of_el_mcrscpy, book_bgnnrs_guide_to_scnng_el_mcrscpy, book_sprngr_hndbk_of_mcrscpy}. Furthermore, its per-pixel nature makes it highly vulnerable to imaging artifacts like shadowing that may otherwise be compensated for by global context-aware image modeling \cite{SLOWKO2019102752, book_phys_prncpls_of_el_mcrscpy, book_bgnnrs_guide_to_scnng_el_mcrscpy, article_rbst_srfc_rcnstrctn_in_sem_tw_bse, chen2026neural}. Recent machine learning approaches attempt to address these analytical constraints but face their own limitations. Existing deep learning methods are often hindered by a lack of domain-specific real-world datasets, reliance on fully supervised training using simulated data \cite{houben2025}, and incomplete image models that fail to generalize across mixed-detector configurations \cite{pca}.

Contrary to previous works, we propose a generalized, data-driven method for decomposing single-view SEM scans from an arbitrary number of detectors $d$ into the following IICs: the material contrast map $\mathbf{c}$, the surface normal map $\vec{\mathbf{n}}$, and the per-detector low-frequency and high-frequency residuals ($\boldsymbol{\phi}_{1 \dots d}$ and $\boldsymbol{\psi}_{1 \dots d}$, respectively). Our method couples a custom differentiable forward image model (\cref{subsec:diff_frwrd_model}) with an encoder-renderer convolutional network architecture (\cref{subsec:iid_network}), and uses \textbf{self-supervised learning} (\cref{subsec:training}) to predict unknown detector parameters during training and inverse-render the IICs at inference.

By excluding high-frequency residuals during re-synthesis, our method enables context-aware denoising. In a user study (\cref{subsec:subjective_eval}), both non-expert observers and experienced SEM operators favored these reconstructions over the raw detector input. We quantitatively evaluate this denoising capability using synthesized high-SNR reference images (\cref{subsec:objective_eval}) and identify a set of most performant architectures via an ablation study (\cref{subsec:ablation}). Finally, we introduce a new dataset of 168 three-channel 1.5\,MP SEM images from the Trinity Detection System\texttrademark, featuring two predominantly BSE-sensitive detectors and one predominantly SE-sensitive detector (\cref{sec:unmix_sem_dataset}).
\section{Related Work}
\label{sec:related_work}
Extracting surface feature maps has a long tradition in SEM image processing, with PS serving as the historical baseline for predicting material contrast and surface height maps. To mitigate PS limitations such as susceptibility to shadowing artifacts caused by topographic occlusions \cite{chen2012,chen2013}, iterative shadowing-compensation models that use modified Lambertian diffuse reflectance have been proposed. However, these analytical solutions remain bound to explicit geometric modeling and rigid multi-BSE detector configurations.

Alternatively, multi-view SEM imaging enables true volumetric 3D reconstruction by capturing multiple scans at distinct sample tilts \cite{eulitz2015,toberg2018,chen2026neural} or using unconventional setups \cite{nanonerf}. This not only makes the process more resource-intensive but also introduces unique challenges, such as temporal material drift and inherently amplified spatial distortions at higher magnifications, necessitating complex implicit or upstream compensation techniques \cite{sutton2007scanningI, sutton2007scanningII}.

In the realm of deep learning, recent efforts have directly predicted surface depth maps \cite{houben2025} or surface feature maps \cite{bals2023,bangaru2022,yasin2024} from multiple BSE detectors. However, these approaches often rely on supervised learning, leaving their efficacy on real-world imagery and mixed-detector setups unverified. Orthogonally, unsupervised linear projections (such as PCA) have demonstrated the viability of isolating underlying IICs without annotations \cite{pca}. Our approach draws theoretical inspiration from this concept, but rather than relying purely on variance maximization, our data-driven method employs specifically crafted architectural elements and loss objectives to enforce semantic control over the extracted components. This allows our method to successfully generalize to the atypical mixed BSE and SE configuration in our dataset.
\section{UnMix-SEM Dataset}
\label{sec:unmix_sem_dataset}
\begin{figure}[t] 
    \centering
    \includegraphics[width=0.85\linewidth]{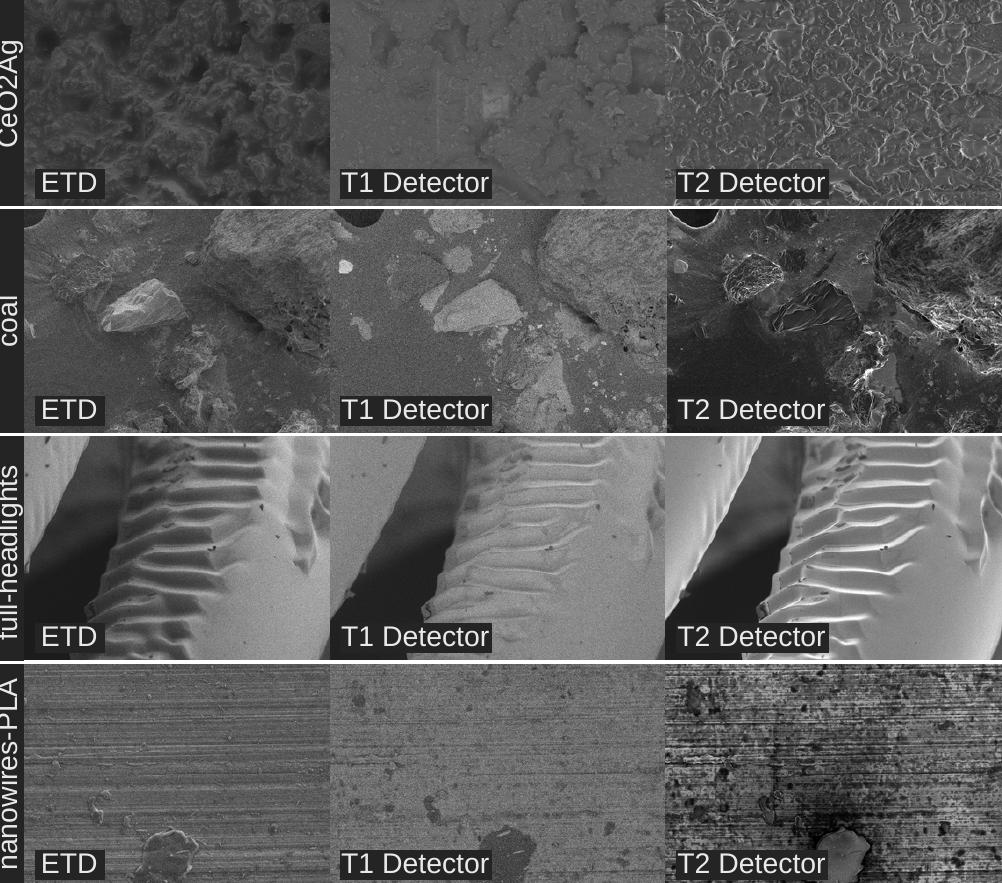}
    \caption{\textbf{Four example triplets} of the \textit{\mbox{UnMix-SEM Dataset}}. Vertical row labels annotate the source specimen name.}  
    \label{fig:dataset_examples}
\vspace{-1em}
\end{figure}

\begin{table}[b]
\centering
\scriptsize
\begin{minipage}{0.9\linewidth}
\begin{tabular*}{\linewidth}{@{\extracolsep{\fill}} lccr @{}}
\toprule
\textbf{Specimen} & \textbf{Samples} & \textbf{Triplets} & \textbf{Share [\%]} \\ \midrule
14MoSiO2          & 8                & 32                & 19.0                \\
BiNi12-DSC        & 5                & 20                & 11.9                \\
brass             & 4                & 16                & 9.5                 \\
CeO2Ag            & 8                & 32                & 19.0                \\
coal              & 4                & 16                & 9.5                 \\
full-headlights   & 4                & 16                & 9.5                 \\
nanowires-PLA     & 1                & 4                 & 2.4                 \\
SBA-15            & 4                & 16                & 9.5                 \\
SiAl1             & 4                & 16                & 9.5                 \\ \midrule
\textbf{Total}    & \textbf{42}      & \textbf{168}      & \textbf{100.0}      \\ \bottomrule
\end{tabular*}
\caption{\textbf{Distribution of samples and triplets in the dataset} by specimen. Each sample was captured in four consecutive scans.}
\label{table:specimen_counts}
\end{minipage}
\end{table} To enable the training of data-driven methods and foster further research, we introduce the novel \mbox{UnMix-SEM} Dataset.
\\
\noindent \textbf{Hardware and Acquisition.} The dataset comprises 168 image triplets captured using an SEM equipped with the Trinity Detection System\texttrademark\ of Thermo Fisher Scientific \cite{trinity}. Triplet images are inherently coregistered as they were captured simultaneously by the three available detectors: the T1 detector (predominantly BSE-sensitive), the T2 detector (predominantly SE-sensitive), and the ETD (mixed-sensitivity). Each image has a resolution of $1536 \times 1024$ pixels at a 16-bit depth. Examples are presented in \cref{fig:dataset_examples}.
\\
\noindent \textbf{Composition and Characteristics.} As summarized in \cref{table:specimen_counts}, the dataset features nine inorganic specimens with diverse structural and compositional profiles. They range from highly determinate, spherical AlSi10Mg particles (\textit{SiAl1} specimen) to self-similar complex structures (\eg, \textit{CeO2Ag}). Each sample (a specific region of the specimen) is captured across four consecutive imaging passes with varying dwell times, providing a distribution of noise profiles under matching geometric configurations. This variation captures detector-specific artifact manifestations, such as ETD shadowing and distinct T2 contrast properties. Additionally, the SNR of each image was estimated using the Autocorrelation Levinson-Durbin Recursion (ACLDR) method \cite{acldr,article_sng_img_snr_estmtn_for_sem_review}. This analysis revealed a significant discrepancy in SNR characteristics among the detectors: the T2 detector degrades at a notably slower rate as dwell times worsen compared to the ETD and T1. The dataset is available at \href{https://github.com/marek-konecny/unmix-sem}{https://github.com/marek-konecny/unmix-sem}.
%
\section{Method}
In this section, we introduce \textbf{UnMix-SEM}: a novel data-driven intrinsic image decomposition (IID) method for extracting surface normals, material contrast, and frequency-specific residuals from single-view SEM scans under arbitrary, uncalibrated multi-detector setups.

\subsection{Preliminary: BSE \& SE Signal Characteristics}
\begin{figure}[t] 
    \centering
    \includegraphics[width=0.9\linewidth]{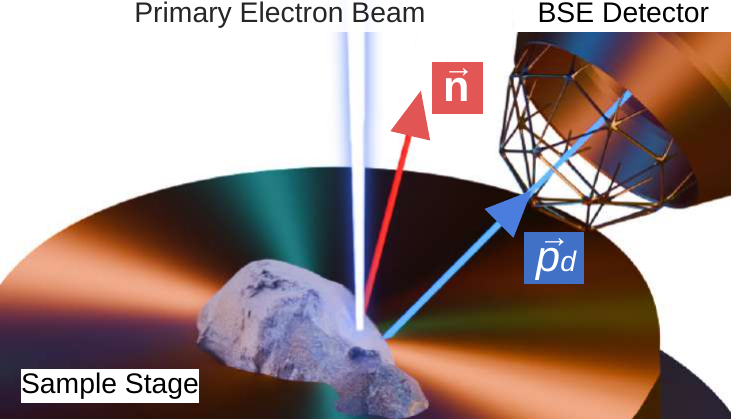}
    \caption{\textbf{Illustration of the BSE-response vector} $\vec{p}_d$ (blue) in relation to the local sample surface normal vector $\vec{\mathbf{n}}$ (red).}  
    \label{fig:n_p_illustration}
    \vspace{-1em}
\end{figure}

The SEM imaging process is driven by the primary electron beam, which scans a rectangular area of the sample in a raster pattern. As the incident primary electrons interact with the sample surface, electrons with varying exit paths and kinetic energies emanate from the interaction volume \cite{book_bgnnrs_guide_to_scnng_el_mcrscpy,book_phys_prncpls_of_el_mcrscpy}. These electrons, some of which are collected by the detectors, are most commonly classified as BSEs and SEs. Due to their higher energy, BSEs tend to follow ballistic paths, and thus the idealized local BSE image intensity $\mathbf{I}_{\text{BSE,d}}$ from detector $d$ can be effectively approximated by the modified Lambertian diffuse reflectance \cite{pca}:
\begin{equation}
    \mathbf{I}_{\text{BSE,d}} \approx \mathbf{c} \, (\vec{p}_d \cdot \vec{\mathbf{n}}),
\end{equation}
where $\mathbf{c}$ is the material contrast map (heavier elements tend to release more BSEs \cite{book_bgnnrs_guide_to_scnng_el_mcrscpy,book_phys_prncpls_of_el_mcrscpy}), $\vec{\mathbf{n}}$ is the local surface normal, and $\vec{p}_d$ is the BSE-response vector of detector $d$. The relationship between $\vec{p}_d$ and $\vec{\mathbf{n}}$ is illustrated in \cref{fig:n_p_illustration}; $\vec{p}_d$~characterizes the detector's orientation along the beam axis, and its magnitude encodes the detector's sensitivity to the incoming BSE signal \cite{pca}.

Conversely, the lower-energy SEs deviate from ballistic paths due to magnetic fields. Their emission depends heavily on vertical surface slope, producing the characteristic edge contrast seen in SE-dominant images $\mathbf{I}_{\text{SE,d}}$ \cite{book_bgnnrs_guide_to_scnng_el_mcrscpy,book_phys_prncpls_of_el_mcrscpy}:
\begin{equation}
    \mathbf{I}_{\text{SE,d}} \approx \mathbf{c}\; \mathbf{n}_z^{-1},
\end{equation}
where $\mathbf{n}_z$ is the vertical component of the surface normal.

\subsection{Differentiable SEM Image Forward Model}
\label{subsec:diff_frwrd_model}
At the core of our IIC decomposition architecture is our differentiable SEM image forward model; within the network, we refer to this model and its learnable parameters as the Differentiable Renderer (DR) module.

First, we define a numerically stable variant of the per-detector SE signal intensity $\mathbf{I}_{\text{SE,d}}^*$ by replacing the secant-function term $\mathbf{n}_z^{-1}$ with an exponential of the angular deviation:
\begin{equation}
    \mathbf{I}_{\text{SE,d}}^* \approx \big(w \, \mathbf{c} + b\big) \, \exp{(\beta (1 - \mathbf{n}_z))},
\end{equation}
where the additional SE shading coefficients $w$, $b$, and $\beta$ serve as additional learnable parameters for more generalized modeling of the SEs yield and the detectors' SE signal response. Next, we define the final generalized per-detector forward image model that accepts the components $\mathbf{c}$, $\vec{\mathbf{n}}$, $\boldsymbol{\phi}_d$, and
$\boldsymbol{\psi}_d$ as inputs:
\begin{equation}
\label{eq:diff_frwrd_model}
\mathbf{I}_d = g_d \big( (1 - \alpha_d) \mathbf{I}_{\text{BSE,d}} + \alpha_d \mathbf{I}_{\text{SE,d}}^* + \boldsymbol{\phi}_d \big) + \boldsymbol{\psi}_d,
\end{equation}
where $g_d$ is the predicted per-detector image gain, $\alpha_d$ serves to linearly interpolate between BSE and SE signal responses, and $\boldsymbol{\phi}_d$ and $\boldsymbol{\psi}_d$ represent the per-detector low-frequency and high-frequency residuals, respectively. This separation of the residuals is structurally motivated. The low-frequency term $\boldsymbol{\phi}_d$ captures contextual physical phenomena that alter the actual electron yield reaching the detector but are not captured by the idealized model (\eg, shadowing, sample charging). Conversely, the high-frequency term $\boldsymbol{\psi}_d$ is appended post-gain $g_d$ to model stochastic detector artifacts, assumed here to be signal-dependent Poisson shot noise \cite{article_sttstcl_mdl_of_sgnl_noise_in_sem,article_effct_of_sht_noise_n_sem_noise_in_sem}:
\begin{equation}
\boldsymbol{\psi}_d = \boldsymbol{\eta}_d\, \sqrt{g_d \big( (1 - \alpha_d) \mathbf{I}_{\text{BSE,d}} + \alpha_d \mathbf{I}_{\text{SE,d}}^* + \boldsymbol{\phi}_d \big)},
\end{equation}
where $\boldsymbol{\eta}_d$ represents the underlying Gaussian white noise predicted by the IIC decomposition module (\cref{subsec:iid_network}).

\subsection{Intrinsic Image Decomposition Module}
\label{subsec:iid_network}
The Intrinsic Image Decomposition (IID) network maps the multi-detector input into a shared latent representation, from which the intrinsic components $\mathbf{c}$, $\vec{\mathbf{n}}$, $\boldsymbol{\phi}_{1 \dots d}$, and $\boldsymbol{\eta}_{1 \dots d}$ are decoded. To preserve high-frequency surface details inherent to SEM imagery, we formulate the baseline IID module using a fully convolutional, non-downsampling architecture. The impact of this choice is evaluated across 36 alternative architectural configurations (including the standard UNet \cite{unet_2015} and hybrid Encoder-UNet variants) in our ablation study (\cref{subsec:ablation}). 

\begin{figure*}[ht] 
    \centering
    \includegraphics[width=0.969\linewidth]{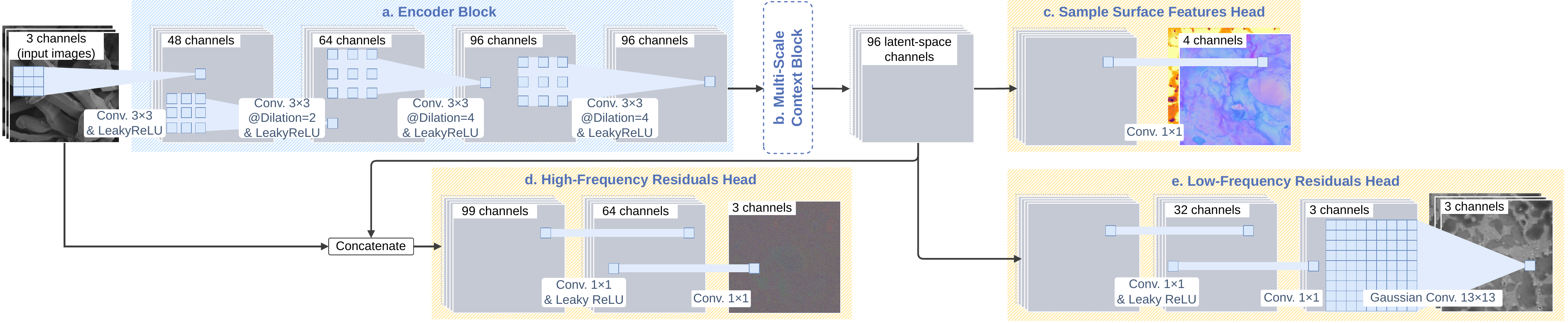}
    \vspace{-0.5em}
    \caption{\textbf{Architecture of the baseline Intrinsic Image Decomposition (IID) module}. The Encoder \textbf{(a)} processes the 3-channel input using $3 \times 3$ convolutions with increasing dilation rates, followed by a Multi-Scale Context (ASPP) block \textbf{(b)} to extract a 96-channel multi-scale latent representation. This shared tensor is routed into three specialized decoding branches: the Sample Surface Features Head \textbf{(c)}, the High-Frequency Residuals Head \textbf{(d)}, and the Low-Frequency Residuals Head \textbf{(e)}, which incorporates a $13\!\times\!13$ Gaussian convolution. A skip connection routes the input images directly into the high-frequency head, offloading noise propagation from the shared latent space.}
    \label{fig:iid_network_diagram}
    \vspace{-1em}
\end{figure*}

As illustrated in \cref{fig:iid_network_diagram}, the proposed baseline network consists of three primary stages:
\\
\noindent \textbf{Encoder Block.} The encoder operates directly on the native image resolution with no downsampling to prevent the loss of high-frequency surface details. It comprises a sequence of four $3\times3$ convolutional layers with successively increasing dilation rates \cite{aspp}. This dilated design gradually expands the spatial receptive field while encoding the input into a high-dimensional local-feature tensor, maintaining a compact parameter footprint.
\\
\noindent \textbf{Multi-Scale Context Block.} To capture broader structural context like low-frequency shadowing and global geometry, the features are processed by an Atrous Spatial Pyramid Pooling (ASPP) block \cite{aspp}, which provides a multi-scale receptive field.
\\
\noindent \textbf{Convolutional Prediction Heads.} The contextualized latent tensor is routed into three parallel convolutional heads to isolate the specific intrinsic components:
\begin{itemize}
    \item \textbf{Sample Surface Features Head:} Infers the material contrast map $\mathbf{c}$ and the surface normal map $\vec{\mathbf{n}}$ (four channels in total). Normal vectors are explicitly normalized and constrained to the front-facing hemisphere during the forward pass: $n_z^* = |n_z|$.
    \item \textbf{Low-Frequency Residuals Head:} Predicts the per-detector parasitic phenomena $\boldsymbol{\phi}_{1 \dots d}$. To strictly enforce the separation of low-frequency artifacts (\eg, local shadowing and edge effects), a fixed $13\times13$ Gaussian smoothing kernel is applied internally within this head.
    \item \textbf{High-Frequency Residuals Head:} Outputs the stochastic white noise map $\boldsymbol{\eta}_{1 \dots d}$, which conditions the Poisson-like shot noise $\boldsymbol{\psi}_{1 \dots d}$ in the forward rendering model (\cref{subsec:diff_frwrd_model}). A skip connection from the raw input images is introduced exclusively to this head, explicitly offloading high-frequency noise propagation from the shared latent space.
\end{itemize}

\subsection{Supplemental Ground Truth Synthesis}
\label{subsec:supplemental_gt}
\begin{figure}[t] 
    \centering
    \includegraphics[width=0.9\linewidth]{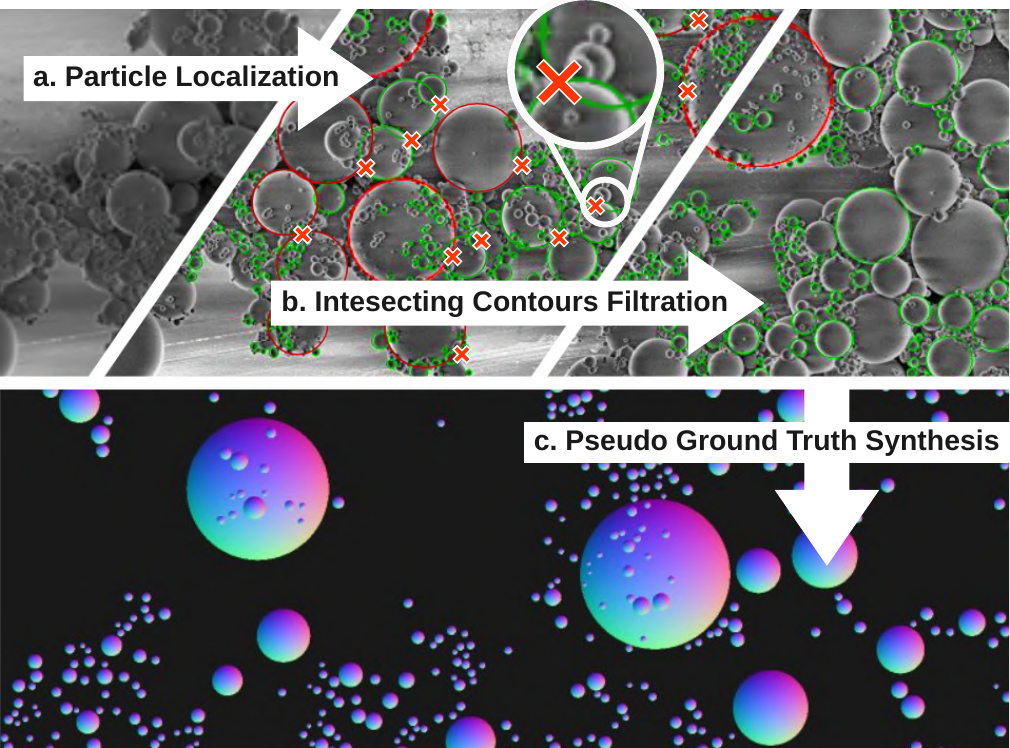}
    \caption{\textbf{The pseudo-ground-truth synthesis procedure} over samples of the \textit{SiAl1} specimen. First, the particles are localized \textbf{(a)}. Sufficiently circular candidates with intersecting contours are eliminated due to depth ambiguity \textbf{(b)}. Validated candidate particles are used to synthesize the $\vec{\mathbf{n}}_{gt}$ map and the $\mathcal{M}_{\mathcal{P}}$ mask \textbf{(c)}.}  
    \label{fig:pseudo_gt_synthesis}
    \vspace{-1em}
\end{figure}

Our model is trained predominantly in a self-supervised manner, as no ground-truth annotations exist for the intrinsic image components. To provide a stable initialization signal for the IIC decomposition (specifically for the surface normals $\vec{\mathbf{n}}$ and material contrast $\mathbf{c}$), we exploit the known geometric and compositional properties of spherical AlSi10Mg particles present in the \textit{SiAl1} specimen of our dataset (\cref{sec:unmix_sem_dataset}). Their well-defined 3D spherical geometry and reasonable assumptions about their material composition serve as a reliable source of sparse pseudo-ground truth. The pseudo-ground-truth synthesis consists of three main stages, as shown in \cref{fig:pseudo_gt_synthesis}: 
\\
\noindent \textbf{Particle Localization.} To handle noise, dense clustering, and extreme particle scale variations, we employ the pre-trained Cellpose-SAM \cite{cellpose_sam} instance segmentation model. Designed for microscopic cellular objects, it assumes radial symmetry and is robust to dense instance clusters. Because its training distribution consists primarily of organic cells featuring bright boundaries and homogeneous internal textures, we explicitly extract contours from the T2 detector images. Driven by the slope-sensitive SE yield, the T2 signal naturally mimics this visual profile through a strong edge response, which we further amplify using CLAHE \cite{clahe}. To explicitly resolve extreme particle-scale disparities, the segmentation is performed in two passes: an initial pass on Gaussian-blurred images to isolate the largest spheres, followed by a secondary pass on the raw images to capture the remaining small particles. The resulting instance segmentation masks are strictly filtered by a circularity threshold of $4\pi a / p^2 \ge 0.85$, where $a$ and $p$ denote the area and perimeter of the mask. The candidate masks are then projected to their nearest circle representation.
\\
\noindent \textbf{Candidate Particle Filtering.} The candidate circles are further filtered by pairwise comparison of their centroid distances relative to their radii: particles with intersecting contours are discarded due to depth ambiguity, while occluding particles are retained. This process yields a sparse, yet reliable set of validated particles $\mathcal{P}$, where each particle $P \in \mathcal{P}$ is parameterized by its centroid $C_P = (C_{Px}, C_{Py})$ and radius $r_P$.
\\
\noindent \textbf{Normals and Composition Mask Synthesis.} For each detected particle $P$, we establish a local coordinate system $(\delta_x, \delta_y) = (x - C_{Px}, y - C_{Py})$. Assuming the particles are perfectly spherical and yield an ideal hemispherical projection, the corresponding surface depth $z$ is analytically derived as $z = (r_P^2 - \delta_x^2 - \delta_y^2)^{\frac{1}{2}}$. The pseudo-ground-truth surface normal $\vec{\mathbf{n}}_{gt}$ at pixel $(x,y)$ within the particle $P$ boundary ($\delta_x^2 + \delta_y^2 < r_P^2$) is then formulated as:
\begin{equation}
\vec{\mathbf{n}}_{gt}(x,y)=\left(\delta_x / r_P, \delta_y / r_P, z/r_P \right).
\end{equation}
To resolve occlusions in dense clusters when synthesizing the $\vec{\mathbf{n}}_{gt}$ maps, we apply the painter's algorithm, where smaller particles are assumed to be closer to the viewing plane as they necessarily rest atop larger ones, given our prior rejection of intersecting contours. We also synthesize a binary mask $\mathcal{M}_{\mathcal{P}}$ that delineates validated particle regions and is defined as:{\small
\begin{equation}
    \mathcal{M}_{\mathcal{P}} = \bigcup_{P \in \mathcal{P}} \left\{ (x,y) \mid (x - C_{Px})^2 + (y - C_{Py})^2 < r_P^2 \right\}.
\end{equation}
}Beyond supervising the surface normal predictions, $\mathcal{M}_{\mathcal{P}}$ is used to enforce a uniform material-contrast prior over the masked regions, assuming that the AlSi10Mg spheres are compositionally homogeneous \cite{slotwinski_2014}.

\subsection{Two-Stage Self-Supervised Training}
\label{subsec:training}
Because intrinsic image decomposition is an ill-posed inverse problem \cite{barrow1978recovering,barron2015shape,snglImgIIDwthtSnglII,Sato2023}, optimizing an end-to-end model exclusively via $L_1$ reconstruction loss yields degenerate solutions (\eg, encoding noise in the material contrast map). To constrain the optimization space, we employ a two-stage training strategy. We start with an end-to-end self-supervised pre-training phase (1) that jointly optimizes the IID module and the detector parameters inside the DR module, utilizing sparse supplemental supervision. This is followed by the noise-isolation fine-tuning phase (2). The learnable DR parameters are $\vec{p}_{1\dots d}$, $w_{1\dots d}$, $b_{1\dots d}$, $\beta_{1\dots d}$, and $\alpha_{1\dots d}$ (refer to \cref{subsec:diff_frwrd_model}); in our implementation, $g_{1\dots d}$ is predicted simply as the average intensity of the input image.
\\
\noindent \textbf{Stage 1: End-to-End Self-Supervised Pre-Training.} In the initial phase, the IID module and DR parameters are jointly optimized from scratch. The primary training objective is the $L_1$ reconstruction loss between the input image tensor and its $d$-channel reconstruction ($\mathcal{L}_{rec}$). To anchor the decomposition, this loss is augmented with the sparse pseudo-ground-truth (\cref{subsec:supplemental_gt}): mean cosine distance from the $\vec{\mathbf{n}}_{gt} \odot \mathcal{M}_{\mathcal{P}}$ reconstruction ($\mathcal{L}_{spheres}$) and a uniformity objective over the predicted material contrast within the particle regions ($\mathcal{L}_{uni-c}$):{
\small
\begin{equation}
    \mathcal{L}_{uni-c} = \frac{1}{|\mathcal{M}_{\mathcal{P}}|} \sum_{i \in \mathcal{M}_{\mathcal{P}}} (\hat{\mathbf{c}}_i - \bar{\mathbf{c}})^2, \quad \bar{\mathbf{c}} = \frac{1}{|\mathcal{M}_{\mathcal{P}}|} \sum_{i \in \mathcal{M}_{\mathcal{P}}} \hat{\mathbf{c}}_i.
\end{equation}
}Finally, a regularization term ($\mathcal{L}_{reg}$) serves four functions: (1) it applies Dirichlet energy penalties \cite{terzopoulos_1986,mumford_1989} on $\mathbf{c}$ and $\vec{\mathbf{n}}$ to suppress high-frequency noise leakage into these structural components, (2) enforces spatial whiteness on the underlying stochastic noise maps $\boldsymbol{\eta}_{1\dots d}$ by penalizing unit-shift autocorrelation, (3) applies an $L_1$ sparsity penalty on the low-frequency residuals $\boldsymbol{\phi}_{1\dots d}$, and (4) guides the detector parameter adaptation per expected detector behavior (\eg, penalizing the BSE-contribution coefficient $1-\alpha$ for the SE-dominant T2 detector). The total pre-training loss ($\mathcal{L}_{PT}$) is defined as a weighted sum of these components:
\begin{equation}
    \mathcal{L}_{PT} = \lambda_{1} \mathcal{L}_{rec} + \lambda_{2} \mathcal{L}_{spheres} + \lambda_{3} \mathcal{L}_{uni-c} + \mathcal{L}_{reg}.
\end{equation}
To ensure stable convergence, the loss weights are scheduled across three progressive stages, gradually releasing constraints on the DR detector parameters, thereby allowing fully autonomous adaptation of DR parameters by the final stage.
\\
\noindent \textbf{Stage 2: Fine-Tuning on Pseudo-annotations.} While the pre-trained model reliably extracts structural components, it struggles to completely isolate high-frequency stochastic artifacts. The subsequent fine-tuning phase explicitly suppresses this noise leakage by anchoring the optimization to high-SNR pseudo-annotations. For each four-scan sample (\cref{sec:unmix_sem_dataset}), the image triplet exhibiting the highest estimated SNR (determined via ACLDR \cite{acldr,article_sng_img_snr_estmtn_for_sem_review}) is selected as a reference. The remaining intra-sample triplets are spatially registered to this reference using cross-correlation peak localization \cite{sicairos_2008} to correct for temporal drift. The pre-trained IID module is inferred on the high-SNR reference triplet to extract reliable pseudo-annotations for the material contrast $\mathbf{c}^*$ and surface normals $\vec{\mathbf{n}}^*$. The network is then fine-tuned on the lower-SNR triplets using the objective $\mathcal{L}_{FT}$:
\begin{align}
\mathcal{L}_{FT} = &\lambda_{4} \mathcal{L}_{rec} + \lambda_{5} \left\| \hat{\mathbf{c}} - \mathbf{c}^* \right\|_1 \nonumber + \lambda_{6} \left\| \hat{\mathbf{n}} - \vec{\mathbf{n}}^* \right\|_1 +
\\
&\lambda_{7} \left\| \boldsymbol{\phi} \right\|_1 + \lambda_{8} \mathcal{L}_{\eta-whiteness}.
\end{align}
During this phase, all detector-specific DR parameters ($\vec{p}_{1\dots d}$, $w_{1\dots d}$, $b_{1\dots d}$, $\beta_{1\dots d}$, $\alpha_{1\dots d}$) are explicitly frozen. By forcing the model to reconstruct identical underlying structural features $\mathbf{c}^*$ and $\vec{\mathbf{n}}^*$ from varied noise realizations of the same sample surface while the DR module is locked, the network is penalized for encoding high-frequency residuals into the structural latent space. We demonstrate the impact of this phase in our ablation study (\cref{subsec:ablation}).
\section{Experiments}
\label{sec:experiments}
For the experiments described below, the IID and DR modules were jointly optimized. The IID module was initialized with random weights, whereas the DR module parameters were initialized deterministically to encode the assumptions about the behavior of the source detectors (\cref{sec:unmix_sem_dataset}). Specifically, BSE projection vectors $\vec{p}_{d} = (\vec{p}_{d,x},\vec{p}_{d,y},\vec{p}_{d,z})$ were initialized to $(0.2, 0.2, 1.0)$ for the ETD, $(0.0, 0.0, 1.0)$ for T1, and $(-0.1, 0.1, 1.0)$ for T2; note that the $\vec{p}_{d,z} = 1.0$ is implicitly fixed during training and inference. SE mixing coefficients $\alpha_d$ were initialized to yield initial SE signal contributions of $27\%$, $12\%$, and $88\%$ for the ETD, T1, and T2 detectors, respectively. The supplementary SE shading parameters were initialized as $\beta=0.5$, $w=1.0$, and $b=0.0$.

Because the dataset's limited size (168 triplets) and high inter-specimen diversity would limit evaluation on a single subset, experiments were conducted across seven training folds (\cref{table:training_folds}). For both the self-supervised pre-training and noise-isolation fine-tuning stages (\cref{subsec:training}), the network was trained over $4000$ epochs using $256 \times 256$ randomly sampled $d$-channel image patches. Each epoch comprised $32$ iterations with a mini-batch size of $128$ patches. The patches were sampled from reflectively padded inputs to mitigate center-sampling bias and promote translation invariance by decoupling edge features from the kernel boundaries. The learning rate was modulated by a scheduler configured to decay it on plateaus.

\begin{table}[ht]
\centering
\scriptsize
\begin{minipage}{0.9\linewidth}
\begin{tabular*}{\textwidth}{@{\extracolsep{\fill}} llr @{}}
\toprule
\textbf{Fold} & \textbf{Evaluation Subset (Specimens)} & \textbf{Evaluation Subset Share} \tabularnewline
\midrule
1 & 14MoSiO2 & $19.0\,\%$ \tabularnewline
2 & BiNi12-DSC & $11.9\,\%$ \tabularnewline
3 & CeO2Ag & $19.0\,\%$ \tabularnewline
4 & nanowires-PLA $\cup$ brass & $11.9\,\%$ \tabularnewline
5 & nanowires-PLA $\cup$ Coal & $11.9\,\%$ \tabularnewline
6 & nanowires-PLA $\cup$ full-headlights & $11.9\,\%$ \tabularnewline
7 & nanowires-PLA $\cup$ SBA-15 & $11.9\,\%$ \tabularnewline
\bottomrule
\end{tabular*}
\vspace{-0.7em}
\caption{\textbf{Composition of the training folds.} The \textit{SiAl1} specimen is excluded from all evaluation subsets, as it is the base for the synthesized supplemental pseudo-ground truth $\vec{\mathbf{n}}_{gt}$, $\mathcal{M}_\mathcal{P}$ (\cref{subsec:supplemental_gt}).}
\label{table:training_folds}
\end{minipage}
\vspace{-1em}
\end{table}

\begin{figure*}[ht]
    \centering
    \includegraphics[width=0.965\linewidth]{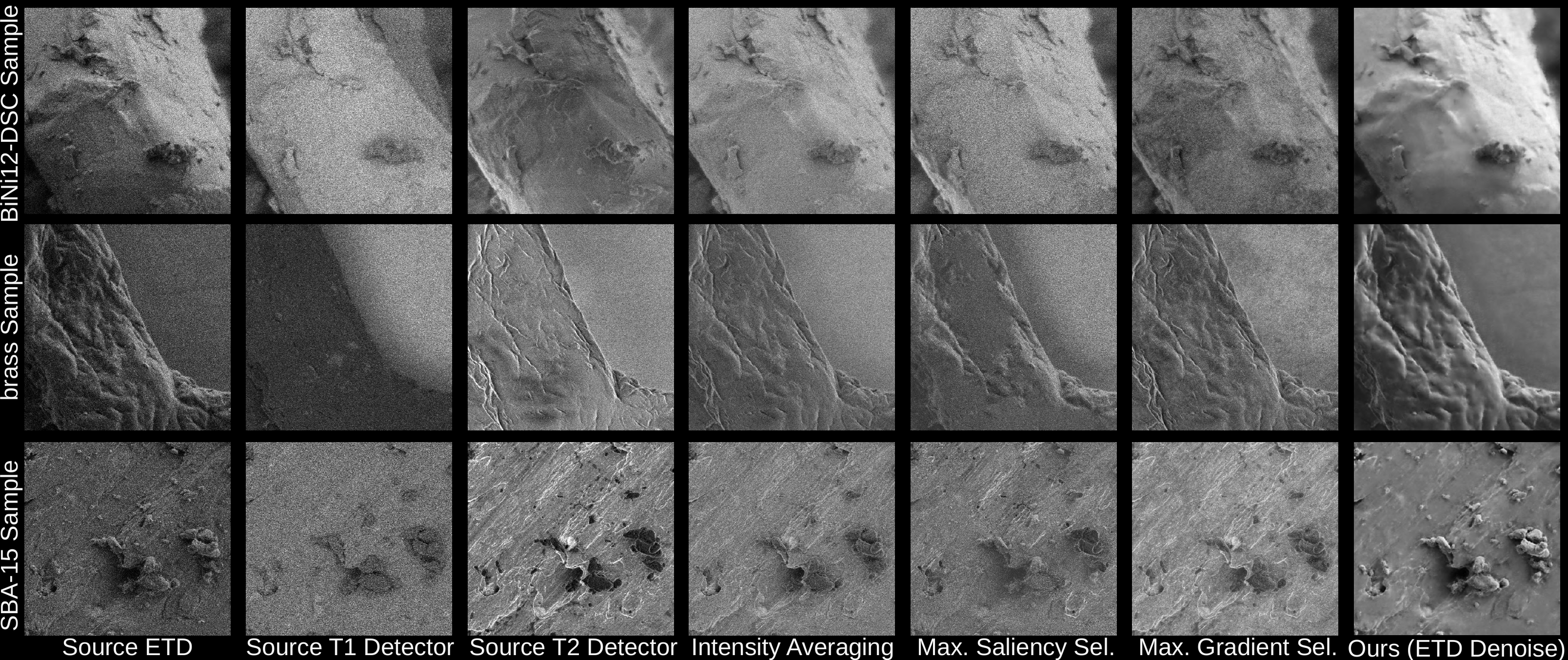}
    \vspace{-0.5em}
    \caption{\textbf{Qualitative comparison} of channel-fusion methods presented in the subjective user study (zoomed for clarity).}
    \label{fig:trials_qualititive_comparison}
    \vspace{-1em}
\end{figure*}

\subsection{Denoising Evaluation via User Study}
\label{subsec:subjective_eval}
Our model performs context-aware denoising by decomposing multi-detector inputs into intrinsic components and re-synthesizing the detector channels via the learned forward model (\cref{eq:diff_frwrd_model}) while explicitly excluding the isolated high-frequency residuals $\boldsymbol{\psi}_{1 \dots d}$.

\begin{figure}[t] 
    \centering
   \hspace*{0.25em}\includegraphics[width=0.95\linewidth]{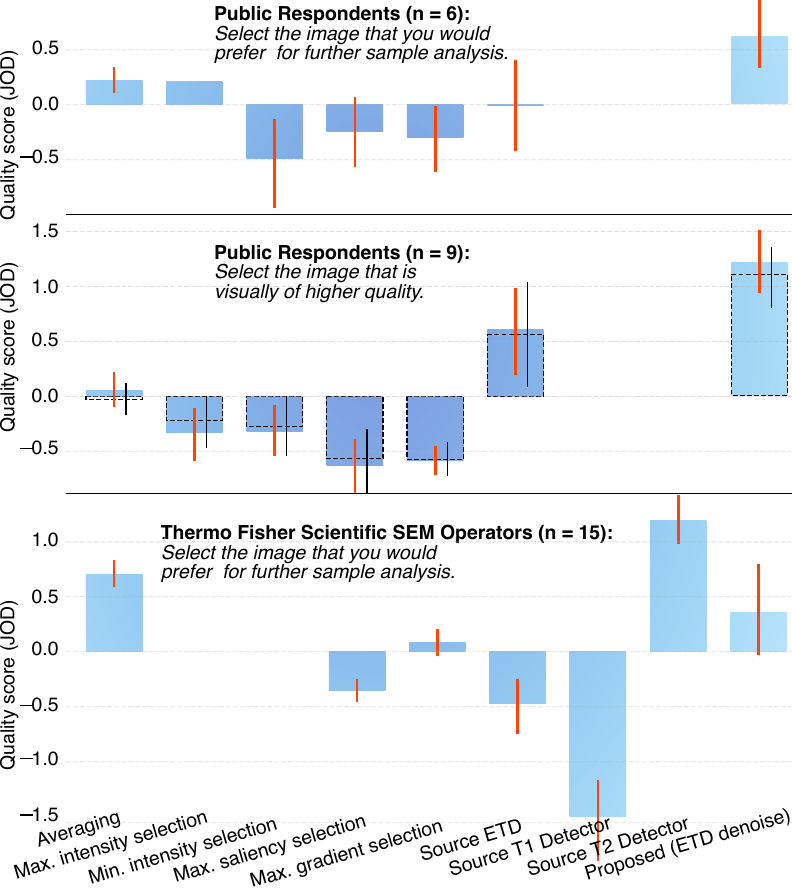}
    \vspace{-0.5em}
    \caption{\textbf{Subjective preference scores in Just-Objectionable-Difference (JOD)} \cite{pwmcmp_2017}. Our denoising method is compared against baseline channel-fusion techniques and raw source images, segmented by respondent group and trial prompt variant.}
    \label{fig:jods}
    \vspace{-1em}
\end{figure}

To evaluate this capability, we conducted a user study with non-expert public respondents and expert SEM operators from Thermo Fisher Scientific. Using a blind pairwise forced-choice protocol \cite{article_comparison_of_4_subjective_methods_for_iqa,article_subjective_and_objective_quality_assessment_of_img} and the \textit{pwcmp} framework \cite{pwmcmp_2017}, we compared our denoised ETD reconstructions against the raw source channels and five baseline per-pixel channel-fusion methods (\cref{fig:trials_qualititive_comparison}): Intensity Averaging, Min./Max. Intensity Selection, Max. Saliency Selection \cite{saliency_2004}, and Max. Local Gradient Selection. To resolve local intensity discontinuities in the latter four methods, channels were fused in the gradient domain prior to intensity integration \cite{poisson_img_editing,poisson_img_fusion}. We selected the lowest-SNR triplets across 13 scenes, comparing 7 of the 9 total image variants per group due to trial-length constraints. Participants were prompted to either \textit{"Select the image that is visually of higher quality."} (Variant 1) or \textit{"Select the image you would prefer for further sample analysis."} (Variant 2).
\\
\noindent \textbf{Results.} As shown in \cref{fig:jods}, 9 public respondents completed Variant 1 and 6 completed Variant 2 (excluding one participant with SEM experience made no statistical difference). Across both prompts, public respondents exhibited a significant preference for our denoised ETD reconstructions (all pairwise $p{<}0.055$). Among the 15 expert operators who completed Variant 2, our ETD reconstructions were not the overall favorite: these experts, being highly detail-oriented, noted a noticeable loss of structural detail in our reconstructions. Conversely, the Averaging method guarantees no loss of detail, so it and the raw T2 input were overall favorites. Nevertheless, our proposed method was still significantly preferred over its corresponding raw ETD input ($p{<}0.01$).

\subsection{Quantitative Denoising Evaluation}
\label{subsec:objective_eval}
We quantitatively evaluate the denoising performance of our method by measuring the PSNR of the reconstructed images against established baseline methods.
\\
\noindent \textbf{Denoising Pseudo-Ground-Truth Synthesis.} Because PSNR is a full-reference objective metric, its evaluation requires clean target images. Given the lack of domain-specific data, we synthesize high-SNR pseudo-ground-truth (PGT) scans by computing an SNR-weighted average of registered, consecutive intra-sample scans from our dataset (\cref{sec:unmix_sem_dataset}). To ensure the reliability of these reference images, we employ a preemptive rejection step to discard low-quality source samples. Specifically, for each individual scan within a sample, the detector channels are first averaged together into a single composite image, and its SNR is estimated using the ACLDR method \cite{acldr}. The maximum estimated SNR among these composite images is then selected as the representative metric for validating the overall sample. After excluding statistical outliers from the set of these maximum SNR values, we apply Otsu's thresholding algorithm \cite{otsu_1979} to retain only the highest-quality samples. In our dataset, this global Otsu thresholding procedure retained only 10 valid PGT samples. Because the 10 retained samples correspond to 5 specimens (\textit{14MoSiO2}, \textit{BiNi12-DSC}, \textit{CeO2Ag}, \textit{Coal}, and \textit{SBA-15}), the objective quantitative denoising evaluation is restricted to the 5 corresponding training folds (Folds 1, 2, 3, 5, and 7). Finally, to construct input-target pairs for the evaluation, these clean PGT images $I^*_i$ are corrupted with signal-dependent Gaussian noise to synthesize degraded input scans; specifically, for a given noise level $\sigma$, the images are degraded by adding a noise term $\epsilon_i \sim \mathcal{N}(0, \sigma^2 I^*_i)$. We synthesize 15 independent noise realizations across 30 test conditions for each valid PGT triplet: one clean baseline ($\sigma=0$) and 29 quadratically spaced noise levels up to $\sigma=2$. Across these conditions, the median corrupted-input PSNR drops from 59.5\,dB at the lowest noise level down to 7.5\,dB at the highest.
\\
\noindent \textbf{Evaluation Protocol.} 
Using these synthetic evaluation pairs, we benchmark our method's denoising performance against clean references across varying noise levels. We first establish a baseline architecture (\texttt{en4L\_ch96\_aspp}, detailed in \cref{fig:iid_network_diagram}) and systematically explore architectural variations in the following ablation study.

\begin{table*}[t]
\centering
\scriptsize
\begin{tabular*}{1.0\textwidth}{@{\extracolsep{\fill}} l l c c c c c c c c c c c @{}}
\toprule
\noalign{\vspace{-0.2em}}
\textbf{Architecture} & \textbf{Params} & \textbf{$\mathbf{\sigma}$=\,0.0} & \textbf{0.002} & \textbf{0.021} & \textbf{0.059} & \textbf{0.117} & \textbf{0.193} & \textbf{0.288} & \textbf{0.402} & \textbf{0.609} & \textbf{0.951} & \textbf{2.0} \\
\noalign{\vspace{-0.2em}}

\midrule \noalign{\vspace{-0.2em}}
\multicolumn{13}{c}{\textbf{Denoised ETD Reconstructions PSNR Mean \& Std. Dev. [dB]}} \\[-0.2em]
\midrule
\texttt{en1L\_ch96\_aspp} & 326.2k & \textbf{33.1±3.1} & \textbf{33.1±2.9} & \textbf{33.0±2.8} & \textbf{31.9±2.1} & 30.8±2.1 & 30.0±1.8 & 26.8±2.2 & 22.5±3.6 & 17.6±3.8 & 13.4±3.4 & 9.5±2.7 \\
\texttt{en2L\_ch48\_aspp} & 88.8k & 31.2±2.6 & 31.2±2.5 & 31.1±2.5 & 31.0±2.3 & 30.5±2.0 & 29.8±1.7 & 29.0±1.4 & 28.1±1.4 & 26.1±1.1 & 22.8±0.7 & 18.0±1.0 \\
\texttt{en2L\_ch96\_aspp} & 337.9k & 32.4±2.9 & 32.4±2.7 & 32.3±2.7 & 31.7±2.4 & 31.2±2.3 & \textbf{30.7±2.1} & 29.8±1.6 & 28.3±1.5 & 25.8±2.3 & 22.9±2.4 & \textbf{18.5±1.0} \\
\texttt{en4L\_ch16\_aspp} & 13.2k & 30.2±2.3 & 30.2±2.2 & 30.2±2.2 & 30.2±2.1 & 30.0±2.1 & 29.6±1.9 & 28.9±1.7 & 28.0±1.4 & 26.3±1.2 & 23.0±1.2 & 17.5±0.7 \\
\texttt{en4L\_ch48\_aspp} & 96.7k & 31.0±2.2 & 31.0±2.0 & 30.9±2.0 & 30.9±2.0 & 30.7±1.9 & 30.4±1.8 & 29.8±1.5 & 28.9±1.3 & 27.0±1.2 & 23.5±1.0 & 17.6±0.7 \\
\texttt{en4L\_ch96\_aspp} & 365.2k & 31.6±2.5 & 31.6±2.3 & 31.5±2.3 & 31.2±2.2 & 30.8±1.9 & 30.4±1.8 & 29.9±1.7 & \textbf{29.3±1.6} & 27.3±1.6 & 23.0±1.4 & 17.0±0.4 \\
\texttt{en8L\_ch48\_aspp} & 111.3k & 31.3±2.0 & 31.3±1.9 & 31.3±1.9 & 31.2±1.9 & 30.9±1.7 & 30.4±1.6 & 29.8±1.5 & 28.8±1.3 & 27.0±1.3 & \textbf{23.7±1.1} & 17.8±0.5 \\
\texttt{unet\_ch48} & 1.9M & 26.7±2.1 & 26.7±2.0 & 26.7±2.0 & 26.4±1.8 & 26.3±1.7 & 26.2±1.6 & 25.1±1.1 & 24.1±0.8 & 23.0±1.5 & 21.3±1.5 & 17.6±2.4 \\
\texttt{en2L\_ch96\_unet} & 2.0M & 26.5±1.2 & 26.5±1.1 & 26.5±1.1 & 26.5±1.1 & 26.5±1.2 & 26.4±1.3 & 25.8±1.0 & 24.5±0.9 & 22.4±2.1 & 18.7±2.4 & 13.3±1.8 \\

\midrule \noalign{\vspace{-0.2em}}
\multicolumn{13}{c}{\textbf{Denoised T1 Detector Reconstructions PSNR Mean \& Std. Dev. [dB]}} \\[-0.2em]
\midrule
\texttt{en1L\_ch96\_aspp} & 326.2k & \textbf{31.7±2.4} & \textbf{31.7±2.3} & \textbf{31.6±2.2} & \textbf{30.9±1.9} & 29.6±1.6 & 29.1±1.6 & 27.5±1.3 & 24.9±1.5 & 21.3±2.1 & 17.8±2.7 & 14.5±3.5 \\
\texttt{en2L\_ch48\_aspp} & 88.8k & 29.0±1.3 & 29.0±1.2 & 29.0±1.2 & 29.0±1.2 & 29.0±1.2 & 28.9±1.2 & 28.7±1.1 & 28.1±0.9 & 26.4±0.7 & 23.4±1.0 & 19.7±1.9 \\
\texttt{en2L\_ch96\_aspp} & 337.9k & 30.8±1.7 & 30.8±1.6 & 30.8±1.6 & 30.6±1.6 & 30.0±1.5 & 29.6±1.5 & 29.1±1.6 & 28.2±1.7 & 25.5±1.4 & 21.8±2.1 & 17.6±2.9 \\
\texttt{en4L\_ch16\_aspp} & 13.2k & 29.7±1.5 & 29.7±1.4 & 29.7±1.4 & 29.6±1.4 & 29.4±1.3 & 29.0±1.2 & 28.3±0.9 & 27.3±0.7 & 25.5±0.6 & 22.8±0.6 & 19.1±1.5 \\
\texttt{en4L\_ch48\_aspp} & 96.7k & 30.2±1.8 & 30.2±1.7 & 30.2±1.7 & 30.2±1.7 & 30.0±1.6 & 29.8±1.4 & 29.2±1.2 & 28.4±1.1 & 26.6±0.9 & \textbf{23.8±0.9} & \textbf{19.7±1.3} \\
\texttt{en4L\_ch96\_aspp} & 365.2k & 30.8±2.2 & 30.8±2.1 & 30.8±2.1 & 30.7±2.0 & \textbf{30.4±1.9} & \textbf{30.1±1.8} & \textbf{29.7±1.8} & \textbf{29.0±1.7} & \textbf{27.2±1.3} & 23.6±0.7 & 19.2±1.5 \\
\texttt{en8L\_ch48\_aspp} & 111.3k & 30.6±2.1 & 30.6±2.0 & 30.6±2.0 & 30.5±2.0 & 30.3±1.8 & 29.7±1.6 & 29.0±1.3 & 27.9±1.1 & 25.8±0.9 & 22.6±0.4 & 18.6±1.5 \\
\texttt{unet\_ch48} & 1.9M & 24.6±2.2 & 24.6±2.1 & 24.6±2.1 & 24.4±2.0 & 24.3±2.0 & 24.2±1.7 & 23.6±1.6 & 23.3±1.3 & 22.5±1.4 & 20.2±1.3 & 17.7±1.9 \\
\texttt{en2L\_ch96\_unet} & 2.0M & 24.4±1.7 & 24.4±1.6 & 24.4±1.6 & 24.4±1.6 & 24.4±1.6 & 24.1±1.6 & 23.9±1.5 & 23.9±1.4 & 22.6±1.5 & 19.9±1.3 & 16.3±1.6 \\

\midrule \noalign{\vspace{-0.2em}}
\multicolumn{13}{c}{\textbf{Denoised T2 Detector Reconstructions PSNR Mean \& Std. Dev. [dB]}} \\[-0.2em]
\midrule
\texttt{en1L\_ch96\_aspp} & 326.2k & 28.3±2.3 & 28.3±2.2 & 28.3±2.2 & 28.2±2.2 & 27.9±2.1 & 27.6±2.1 & 27.2±1.9 & 26.3±1.5 & 24.1±1.2 & 21.1±1.8 & 16.5±1.8 \\
\texttt{en2L\_ch48\_aspp} & 88.8k & \textbf{30.1±3.2} & \textbf{30.1±3.1} & \textbf{30.1±3.0} & \textbf{29.9±2.8} & 29.3±2.5 & 28.6±2.0 & 27.7±1.6 & 26.7±1.4 & 25.0±1.3 & 22.8±1.4 & 18.7±0.8 \\
\texttt{en2L\_ch96\_aspp} & 337.9k & 29.9±3.0 & 29.9±2.9 & 29.9±2.9 & 29.8±2.8 & 29.5±2.7 & \textbf{29.2±2.5} & 28.7±2.3 & 27.9±2.1 & 26.3±2.0 & 23.9±1.8 & 19.2±1.9 \\
\texttt{en4L\_ch16\_aspp} & 13.2k & 27.6±2.7 & 27.6±2.5 & 27.6±2.5 & 27.6±2.5 & 27.5±2.5 & 27.4±2.4 & 27.2±2.3 & 26.9±2.1 & 26.2±1.9 & 24.9±1.6 & \textbf{21.1±1.6} \\
\texttt{en4L\_ch48\_aspp} & 96.7k & 28.6±2.6 & 28.6±2.4 & 28.6±2.4 & 28.5±2.4 & 28.5±2.4 & 28.3±2.3 & 28.0±2.2 & 27.6±2.0 & 26.7±1.6 & 25.1±1.3 & 20.9±1.2 \\
\texttt{en4L\_ch96\_aspp} & 365.2k & 29.9±3.1 & 29.9±3.0 & 29.9±3.0 & 29.8±2.9 & \textbf{29.6±2.8} & 29.2±2.6 & \textbf{28.8±2.3} & \textbf{28.2±2.1} & \textbf{27.1±1.9} & \textbf{25.2±1.6} & 20.5±1.2 \\
\texttt{en8L\_ch48\_aspp} & 111.3k & 27.9±2.7 & 27.9±2.5 & 27.9±2.5 & 27.9±2.5 & 27.8±2.5 & 27.7±2.4 & 27.5±2.3 & 27.2±2.2 & 26.5±1.9 & 25.0±1.5 & 21.0±1.2 \\
\texttt{unet\_ch48} & 1.9M & 24.3±3.3 & 24.3±3.1 & 24.3±3.1 & 24.4±3.2 & 24.3±3.2 & 24.0±3.0 & 23.9±3.0 & 23.2±2.8 & 21.6±2.0 & 20.4±1.1 & 18.6±1.4 \\
\texttt{en2L\_ch96\_unet} & 2.0M & 25.0±3.3 & 25.0±3.1 & 25.0±3.1 & 25.0±3.1 & 24.8±3.1 & 24.9±3.2 & 24.6±3.1 & 24.5±3.1 & 23.1±2.3 & 21.8±2.1 & 20.4±2.2 \\
\noalign{\vspace{-0.2em}}
\bottomrule
\end{tabular*}
\vspace{-0.9em}
\caption{\textbf{Denoising performance statistics of select architectural variants} per noise level $\sigma$, aggregated across evaluation folds.}
\vspace{-1.0em}
\label{tab:abl_psnr}
\end{table*}

\subsection{Ablation Study}
\label{subsec:ablation}
To assess the impact of receptive field and network capacity, we evaluate 36 fine-tuned architectural variants across three structural families with varying context mechanisms, encoder depth ($L \in \{1, 2, 4, 8\}$), and shared latent tensor width ($C \in \{8, 16, 48, 96\}$), while sharing identical decoding heads, differentiable renderer module, and training:
\begin{itemize}
    \item \textbf{Encoder+ASPP} (\texttt{enL\_chC\_aspp}, 16 variants): Our non-downsampling baseline. An $L$-layer dilated convolutional encoder scales geometrically to width $C$, followed by a full-resolution ASPP block.
    \item \textbf{Pure UNet} (\texttt{unet\_chC}, 4 variants): A standard pyramidal downsampling architecture featuring a fixed-capacity trunk (32 to 256 internal channels), varying only in the final output projection to $C$ latent channels.
    \item \textbf{Encoder+UNet} (\texttt{enL\_chC\_unet}, 16 variants): A hybrid design, serially combining the variable $L$-layer encoder stem with the fixed-capacity UNet trunk.
\end{itemize}

\noindent \textbf{Results and Discussion.} 
Performance across all architectural families is summarized in \cref{tab:abl_psnr} with representative examples. The baseline (\texttt{en4L\_ch96\_aspp}) exhibits strong denoising capabilities, achieving an average PSNR gain of +7.4\,dB over corrupted inputs and improves SSIM \cite{ssim_2004}: median PSNR gains peak at approximately +14.5\,dB for severely degraded inputs (10 to 15\,dB) and remain above +12\,dB for inputs below 20\,dB. Conversely, high-PSNR inputs (above 30\,dB) saturate at roughly 30.5\,dB (ranging from 29.9 to 31.6\,dB across detectors on noise-free PGT images). This saturation reflects high-frequency attenuation, consistent with the expert feedback in \cref{subsec:subjective_eval}. Despite differing detector noise characteristics (\cref{sec:unmix_sem_dataset}), the gains remain consistent across all three channels.

Across families, non-downsampling ASPP designs consistently outperform UNet variants. Three UNet runs suffered parameter collapse during pre-training (\texttt{unet\_ch48} on Fold~5, \texttt{enc2L\_ch8\_unet} on Fold~7, \texttt{en2L\_ch96\_unet} on Fold~2). Combined with the UNet-family's lower PSNR ceiling (approx\onedot27\,dB), these results demonstrate that non-downsampling ASPP architectures (peaking above 31\,dB) provide superior $\boldsymbol{\psi}_d$ isolation despite using at least 5$\times$ fewer parameters.

\section{Conclusion}
We present a data-driven approach for decomposing single-view, multi-detector scanning electron microscope (SEM) images from arbitrary detector types into intrinsic surface normals, material contrast, and frequency-specific residuals. Coupling a non-downsampling convolutional network with a differentiable forward image model enables self-supervised parameter adaptation without explicit geometric calibration. Evaluated on the newly introduced \mbox{UnMix-SEM} Dataset, this approach achieves context-aware denoising by excluding high-frequency residuals during image re-synthesis, yielding a mean PSNR improvement of +13.3\,dB on severe input noise ($\sigma\!\approx\!0.4$). In a subjective user study, non-expert respondents strongly favored our denoised reconstructions over both baseline fusion techniques and raw inputs, since our method reliably restores heavily corrupted scans. Expert SEM operators likewise showed a significant preference for our reconstructions over the raw ETD scans; for high-SNR inputs, however, their sensitivity to subtle structural attenuation revealed a trade-off between aggressive noise suppression and finest-detail retention (consistent with the observed PSNR ceiling). To balance this trade-off, future research will focus on refining the architecture and training protocol to better isolate the high-frequency component $\boldsymbol{\psi}_d$ across all input noise levels.

\newpage
\section*{Acknowledgements}

We sincerely thank A.\ Kučera and B.\ Přibyl of Thermo~Fisher Scientific for their assistance in acquiring the experimental dataset and conducting the subjective expert trials. Additionally, we sincerely thank all the public and expert respondents who participated in these trials. 
\linebreak
This work was supported by the Technology Agency of the Czech Republic within the SIGMA Programme under Project \mbox{No.\ TQ28000003}, \emph{National Centre for Artificial Intelligence}. Computational resources were supported by the Ministry of Education, Youth and Sports of the Czech Republic through the e-INFRA CZ (ID: 90254).

\section*{LLM Usage Statement}
We used open-weight models (GLM) and Gemini (Google) as writing and code-implementation assistants. In drafting the manuscript and supplementary materials, these models were used to refine the grammar and wording of author-produced content. They assisted in creating scripts for producing the visualizations in the manuscript and supplementary materials; the ablation-study PBS orchestrator scripts were largery LLM-generated. All LLM-generated text and code were reviewed and manually edited or approved by the authors.
{
    \small
    \bibliographystyle{ieeenat_fullname}
    \bibliography{main}
}

\appendix
\clearpage
\maketitlesupplementary
\setcounter{page}{1}
\counterwithin*{table}{section}
\counterwithin*{figure}{section}
\counterwithin*{equation}{section}
\renewcommand{\thetable}{\thesection\arabic{table}}
\renewcommand{\thefigure}{\thesection\arabic{figure}}
\renewcommand{\theequation}{\thesection\arabic{equation}}

\section{Pseudo-Ground-Truth Sample Selection}
\label{supsec:pgt_selection}
Here we detail the denoising pseudo-ground-truth (PGT) synthesis denoted in \cref{subsec:objective_eval}.

Full-reference metrics such as PSNR and SSIM require clean reference images, and no corpus of reference clean SEM micrographs exists for this specific domain. No-reference SNR estimation with ACLDR supports relative comparison but is unreliable in absolute terms, and an SNR estimate alone cannot reliably quantify how much fine image detail a method preserves. The noise level of real scans is, in addition, neither controlled nor known, so real data alone cannot support comparison across degradation levels. The objective evaluation therefore synthesizes its own references: high-SNR PGT images built from the dataset's own scans, corrupted with synthetic noise at controlled levels.

The dataset is composed of sample groups that capture identical surface regions of the same specimen across consecutive scans, which makes registered averaging applicable. Under the SEM image model, each scan is the sum of a shared deterministic signal and a random residual. If the residuals of the $N$ registered scans are independent and identically distributed with variance $\sigma^2$, the variance of the averaged residual reduces to $\sigma^2/N$, so the SNR of the average exceeds that of any single scan by approximately $\sqrt{N}$ (under equal weighting; the SNR weights of \cref{eq:supp_pgt_weighted_average} trade part of this gain for robustness to unequal scan quality).

\begin{figure}[h]
    \makebox[\linewidth][c]
    {\includegraphics[width=1.0\linewidth]{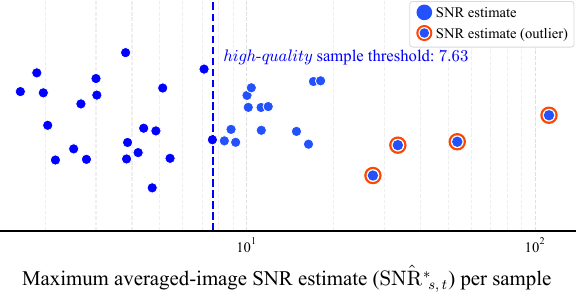}}
    \caption{\textbf{PGT sample selection by Otsu thresholding.} Per-sample maximum composite SNR estimates on a logarithmic axis. Statistical outliers (ring markers) are excluded prior to thresholding; the Otsu threshold ($7.63$) retains 10 valid PGT samples across 5 specimens.}
    \label{fig:otsu_threshold_distribution}
\end{figure}

The selection-to-synthesis pipeline operates per sample. Let a scan triplet be defined as $t = (I_{\mathrm{ETD}}, I_{\mathrm{T1}}, I_{\mathrm{T2}})$. For each triplet $t \in s$ of a 4-scan sample $s = (t_1, t_2, t_3, t_4)$ containing distinct triplets, the three detector channels are averaged into a single composite image, and the SNR of this composite $\hat{\mathrm{SNR}}_{s,t}$ is estimated with ACLDR. One triplet per sample is designated as the reference triplet; the remaining triplets are spatially registered to it via cross-correlation peak localization to correct for drift between consecutive scans. The maximum $\hat{\mathrm{SNR}}_{s,t}$ over the triplets of a sample serves as the representative sample quality statistic. The per-sample maxima span more than two orders of magnitude, thus their distribution is displayed on a logarithmic axis in \cref{fig:otsu_threshold_distribution}. Samples outside the interquartile-range bounds are excluded as statistical outliers prior to thresholding. Otsu's thresholding algorithm is applied to the remaining distribution to determine the split between low- and high-quality samples. The resulting threshold of $7.63$ retains 10 valid PGT samples.

For each accepted sample, the PGT image of detector channel $d \in \{\mathrm{ETD},\mathrm{T1},\mathrm{T2}\}$ is the SNR-weighted average of the registered scan triplets:
\begin{equation}
I^*_{s,d} = \frac{1}{\sum_t \hat{\mathrm{SNR}}_{s,t}} \sum_t \hat{\mathrm{SNR}}_{s,t}\; I_{s,t,d},
\label{eq:supp_pgt_weighted_average}
\end{equation}
where $I_{s,t,d}$ denotes the detector channel $d$ image of triplet $t$ within sample $s$. This weighting emphasizes the highest-SNR scans, so the per-sample maximum SNR governs reference quality; samples below the Otsu threshold are rejected before PGT synthesis. The 10 retained samples correspond to 5 of the 7 specimens (\textit{14MoSiO2}, \textit{BiNi12-DSC}, \textit{CeO2Ag}, \textit{Coal}, and \textit{SBA-15}; refer to \cref{sec:unmix_sem_dataset}), so the objective evaluation of \cref{subsec:objective_eval} is restricted to the training folds 1, 2, 3, 5, and 7. The held-out specimens of folds 4 and 6 contribute no Otsu-accepted samples and are absent from all aggregated objective results reported in the main paper and this supplement.

\begin{figure*}[t] 
    \centering
    \hspace{-0.025\linewidth}
    \includegraphics[width=1.021\linewidth]{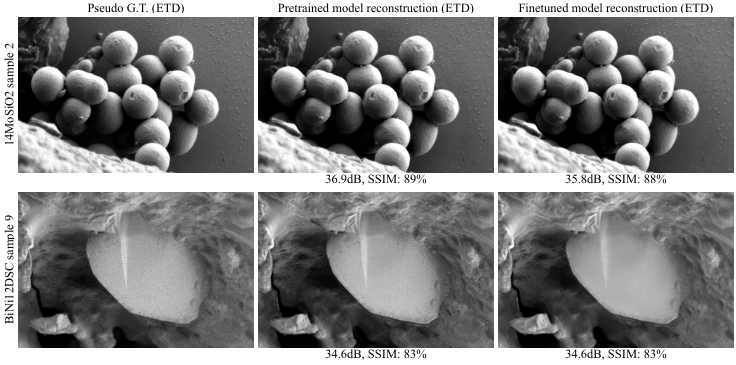}
    \vspace{-1.5em}
    \caption{\textbf{Qualitative comparison of denoising behavior} between the pretrained and noise-isolation fine-tuned model of the \texttt{en4L\_ch96\_aspp} architecture when denoising \textit{clean} pseudo-ground-truth ($5\times$ zoom).}
    \label{fig:pre_vs_ft_reconstruction}
\end{figure*}

\section{Extended Ablation Study Results}
\label{supsec:ablation_extended}
Here we extend the view of ablation study results of \cref{subsec:ablation} to all 36 architectural variants. \cref{tab:abl_psnr_ssim_all_ETD,tab:abl_psnr_ssim_all_T1,tab:abl_psnr_ssim_all_T2} report PSNR and SSIM statistics per noise level $\sigma$ for each of the three detector channel reconstructions (ETD, T1, T2). All values are aggregated across the five evaluation folds (1, 2, 3, 5, and 7; refer to \cref{supsec:pgt_selection}) over 15 noise realizations per condition. The 11 tabulated $\sigma$ columns are an evenly spaced subset of the 30 evaluated conditions (the clean baseline $\sigma{=}0$ and 29 noise levels). The trends observed on the representative subset (\cref{tab:abl_psnr}) hold across the full grid: the non-downsampling ASPP architectures outperform the UNet-based variants, which exhibit a lower PSNR ceiling. Three UNet runs suffered parameter collapse during pre-training and produced no valid evaluation (\texttt{unet\_ch48} on fold 5, \texttt{en2L\_ch96\_unet} on fold 2, \texttt{enc2L\_ch8\_unet} on fold 7); their aggregate statistics are computed over the remaining folds.

The effect of the noise-isolation fine-tuning phase across the full architecture grid is summarized in \cref{fig:psnr_vs_sigma_all,fig:ssim_vs_sigma_all}: pre-trained models (dashed) versus fine-tuned models (solid) per architecture and detector channel. Fine-tuning improves reconstruction quality at moderate and high noise levels, but slightly reduces it on near-clean inputs. This reduction has two plausible causes. First, it may genuinely be explained by the method's tendency to suppress high-frequency details. However, it may also stem from imperfections in the synthesized pseudo-ground-truth. As shown in \cref{fig:pre_vs_ft_reconstruction}, the pseudo-ground-truth itself contains residual noise, which the fine-tuned model suppresses, thereby skewing evaluation on these nominally clean inputs.

\subsection{Qualitative Denoising Examples}
\label{subsec:qualitative_denoising}
\cref{fig:denoising_progression} shows the baseline architecture's denoised reconstruction quality per select noise levels ($\sigma = 0.193$, $0.535$, $2.0$) for two example samples, with the synthesized pseudo ground truth as reference.

\section{Loss Weights and Regularization Objectives}
\label{supsec:loss_weights}
The pre-training and fine-tuning objectives $\mathcal{L}_{PT}$ and $\mathcal{L}_{FT}$ of \cref{subsec:training} are weighted sums of several terms. This section enumerates the individual objectives, explains their role in the decomposition, and reports the loss weights ($\lambda$) used for all conducted experiments. Per the shared training schedules of the ablation grid (\cref{subsec:ablation}), the same weights apply to every architectural variant.

\noindent \textbf{Data fidelity and pseudo-ground-truth supervision.} The reconstruction term $\mathcal{L}_{rec}$, being a $L_1$ penalty between the input scans and full reconstructions, drives the differentiable forward model (\cref{eq:diff_frwrd_model}) to explain the input scans. The sparse pseudo-ground-truth terms anchor the decomposition on the \textit{SiAl1} particles (\cref{subsec:supplemental_gt}): $\mathcal{L}_{spheres}$ is the mean cosine distance between the predicted and synthetic surface normals $\vec{\mathbf{n}}_{gt}$ within the particle mask $\mathcal{M}_{\mathcal{P}}$, and $\mathcal{L}_{uni-c}$ penalizes the variance of the predicted material contrast inside $\mathcal{M}_{\mathcal{P}}$ under the assumption of compositionally homogeneous spheres.

\noindent \textbf{Regularization ($\mathcal{L}_{reg}$).} $\mathcal{L}_{reg}$ is itself a weighted sum $\mathcal{L}_{reg} = \sum_{j} \lambda_{j} \mathcal{L}_{j}$ over the regularization objectives $\mathcal{L}_{j}$ enumerated below and denoted in the middle section of \cref{tab:supp_pretraining_weights}. The four functions of $\mathcal{L}_{reg}$ enumerated in \cref{subsec:training} decompose into the following terms. (1)~Dirichlet energy penalties are applied separately to the surface-normal slope components $n_x$ and $n_y$ ($\mathrm{Dir}_{\vec{\mathbf{n}}}$) and to the material contrast map ($\mathrm{Dir}_{\mathbf{c}}$), suppressing high-frequency noise leakage into these structural components. (2)~The stochastic noise maps $\boldsymbol{\eta}_{1\dots d}$ are pushed toward spatial whiteness by penalizing their 1-shift autocorrelation ($\mathcal{L}_{\boldsymbol{\eta}\text{-ac}}$), and toward mutual independence across detectors by penalizing inter-detector cross-covariance ($\mathcal{L}_{\boldsymbol{\eta}\text{-xcov}}$); the latter is omitted during fine-tuning, where the noise maps are only constrained to remain spatially white.\linebreak (3)~An $L_1$ sparsity penalty on the low-frequency residuals $\boldsymbol{\phi}_{1\dots d}$ discourages the model from absorbing reconstruction errors into this residual term. (4)~Detector-guidance priors bias the DR parameter adaptation toward expected detector behavior during early training: penalizing the horizontal components of the T1 BSE-response vector $\vec{p}_{\mathrm{T1}}$ toward zero keeps $\vec{p}_{\mathrm{T1}}$ parallel to the primary beam axis, as expected for the coaxial T1 detector; penalizing $\alpha_{\mathrm{T1}}$ encodes the expectation that the T1 response is BSE-dominant; penalizing $1-\alpha_{\mathrm{T2}}$ encodes the expectation that the T2 response is SE-dominant. A zero-tilt prior, $\left| \overline{n_x} \right| + \left| \overline{n_y} \right|$ over the patch means of the surface-normal slope components, penalizes a global sample-stage tilt bias in the predicted normal maps.

\noindent \textbf{Weight scheduling.} As stated in \cref{subsec:training} and enumerated in \cref{tab:supp_pretraining_weights}, the pre-training weights are scheduled across three progressive stages for increased stability during the initial phases: Stage~1 covers epochs 1--500, Stage~2 epochs 501--1500, and Stage~3 epochs 1501--4000 (of the $4000$ pre-training epochs). The  Dirichlet penalty on $\vec{\mathbf{n}}$ and the detector-guidance priors are fully disabled (zero weight) by the final stage, allowing autonomous adaptation of all DR parameters. Simultaneously, the reconstruction weight increases so that data fidelity dominates at the end of the schedule.

\begin{table}[t]
\centering
\scriptsize
\begin{tabular*}{\linewidth}{@{} l l r r r @{}}
\toprule
\textbf{$\boldsymbol{\mathcal{L}_{PT}}$ Objective} & \textbf{Weight $\boldsymbol{\lambda_j}$:} & \textbf{Stage 1} & \textbf{Stage 2} & \textbf{Stage 3} \\
\midrule
Reconstruction $\mathcal{L}_{rec}$ & & $1$ & $10$ & $50$ \\
Sphere normals $\mathcal{L}_{spheres}$ & & $1$ & $1.5$ & $1.5$ \\
Contrast uniformity $\mathcal{L}_{uni-c}$ & & $10^{3}$ & $10^{2}$ & $10^{2}$ \\
\midrule
Dirichlet energy $\mathrm{Dir}_{\vec{\mathbf{n}}}$ & & $2$ & $10$ & $0$ \\
Dirichlet energy $\mathrm{Dir}_{\mathbf{c}}$ & & $2$ & $10$ & $10^{2}$ \\
$\boldsymbol{\phi}$ sparsity & & $1$ & $1$ & $2$ \\
$\boldsymbol{\eta}$ whiteness $\mathcal{L}_{\boldsymbol{\eta}\text{-ac}}$ & & $10^{4}$ & $10^{5}$ & $10^{7}$ \\
$\boldsymbol{\eta}$ inter-det.\ covariance $\mathcal{L}_{\boldsymbol{\eta}\text{-xcov}}$ & & $5{\cdot}10^{3}$ & $10^{5}$ & $10^{7}$ \\
\midrule
$\vec{p}_{\mathrm{T1}}$ in-plane magnitude & & $0.5$ & $1$ & $0$ \\
T1 SE mixing $\alpha_{\mathrm{T1}}$ & & $0.5$ & $1$ & $0$ \\
T2 BSE mixing $1{-}\alpha_{\mathrm{T2}}$ & & $0.5$ & $1$ & $0$ \\
Zero-tilt prior $\left| \overline{n_x} \right| + \left| \overline{n_y} \right|$ & & $1$ & $1$ & $1$ \\
\bottomrule
\end{tabular*}
\vspace{-0.5em}
\caption{\textbf{Pre-training loss weights} ($\mathcal{L}_{PT}$) per schedule stage. The upper block lists the data-fidelity and supervision terms; the middle block the $\mathcal{L}_{reg}$ terms; the lower block the detector-guidance priors, which are fully disabled by the final stage.}
\label{tab:supp_pretraining_weights}
\end{table}

\noindent \textbf{Fine-tuning.} The noise-isolation fine-tuning phase (\cref{subsec:training}) optimizes $\mathcal{L}_{FT}$ with the DR parameters frozen, anchoring the structural predictions to the pseudo-annotations $\mathbf{c}^{*}$, $\vec{\mathbf{n}}^{*}$ extracted from the high-SNR reference triplet. Its weights are listed in \cref{tab:supp_finetuning_weights}; note that the two structural anchor terms dominate the objective, while the $\boldsymbol{\eta}$-whiteness and $\boldsymbol{\phi}$-sparsity regularizers carry over from the end of the pre-training schedule (with lowered emphasis on the $\boldsymbol{\eta}$-whiteness).

\section{Qualitative Examples of the Predicted\linebreak Intrinsic Image Components}
\label{supsec:iics}
\cref{fig:iics_1,fig:iics_2,fig:iics_3,fig:iics_4} present examples of the intrinsic image components predicted by the fine-tuned baseline architecture on clean PGT inputs across the dataset. Each row corresponds to one triplet, while a pair of lower- and higher-quality triplets was selected per source sample. All panels show the same $456{\times}684$\,px crop of the source scan ($5\times$ zoom). The residual columns use a fixed, symmetric display range of $\pm 0.5$ that is shared across images. The high-frequency residual $\boldsymbol{\psi}$ captures the channel-independent noise that the fine-tuning phase teaches the model to exclude from the denoised reconstructions.

\begingroup
\renewcommand{\thetable}{C\arabic{table}}%
\setcounter{table}{1}%
\begin{table}[t]
\centering
\scriptsize
\begin{tabular*}{\linewidth}{@{\extracolsep{\fill}} l r}
\toprule
\textbf{$\boldsymbol{{\mathcal{L}_{FT}}}$ Objective} & \textbf{Weight $\boldsymbol{\lambda_j}$}\\
\midrule
Reconstruction $\mathcal{L}_{rec}$ & $50$ \\
Surface normal anchor $\left\| \hat{\vec{\mathbf{n}}} - \vec{\mathbf{n}}^{*} \right\|_1$ & $10^{2}$ \\
Material contrast anchor $\left\| \hat{\mathbf{c}} - \mathbf{c}^{*} \right\|_1$ & $10^{2}$ \\
$\boldsymbol{\phi}$ sparsity & $2$ \\
$\boldsymbol{\eta}$ whiteness $\mathcal{L}_{\boldsymbol{\eta}\text{-ac}}$ & $10^{4}$ \\
\bottomrule
\end{tabular*}
\vspace{-0.5em}
\caption{\textbf{Fine-tuning loss weights} ($\mathcal{L}_{FT}$).}
\label{tab:supp_finetuning_weights}
\vspace{32.5ex}
\end{table}
\endgroup

\section{Inference Cost}
\label{supsec:inference_cost}
\cref{tab:abl_inference_cost_all} reports the empirically measured inference cost of all 36 architectural variants for one detector triplet at the full dataset resolution of $3{\times}1023{\times}1534$: peak activation memory (fp32, single forward pass), FLOPs, and end-to-end latency. To demonstrate the method's efficiency and viability even on hardware without GPU acceleration, we measured the latency on an Apple M3 using the PyTorch CPU backend pinned to 4 threads. Without domain-specific optimizations, quantization, or kernel fusion, the baseline \texttt{en4L\_ch96\_aspp} required 6.5\,s, the fastest architecture (\texttt{enc2L\_ch8\_aspp}) took 0.56\,s, and the most expensive variant (\texttt{enc8L\_ch96\_aspp}) took 8.1\,s. Peak memory usage did not exceed 2.9\,GiB.

\begingroup
\renewcommand{\thetable}{B\arabic{table}}%
\setcounter{table}{0}%
\begin{table*}[t]
\centering
\scriptsize
\setlength{\tabcolsep}{3.0pt}
\begin{tabular*}{1.0\textwidth}{@{\extracolsep{\fill}} l l c c c c c c c c c c c @{}}
\toprule
\noalign{\vspace{-0.2em}}
\textbf{Architecture} & \textbf{Params} & \textbf{$\mathbf{\sigma}$=\,0.0} & \textbf{0.002} & \textbf{0.021} & \textbf{0.059} & \textbf{0.117} & \textbf{0.193} & \textbf{0.288} & \textbf{0.402} & \textbf{0.609} & \textbf{0.951} & \textbf{2.0} \\
\noalign{\vspace{-0.2em}}
\midrule \noalign{\vspace{-0.2em}}

\multicolumn{13}{c}{\textbf{Denoised ETD Reconstructions PSNR Mean \& Std. Dev. [dB]}} \\[-0.2em]
\midrule
\texttt{enc1L\_ch8\_aspp} & 3.8k & 27.1±3.6 & 27.1±3.4 & 27.1±3.4 & 27.0±3.3 & 26.8±3.0 & 26.5±2.5 & 25.7±1.9 & 23.8±1.8 & 21.7±1.9 & 19.5±2.0 & 15.6±1.3 \\
\texttt{enc2L\_ch8\_aspp} & 4.0k & 31.1±2.7 & 31.1±2.6 & 31.1±2.6 & 31.0±2.5 & 30.6±2.2 & 29.7±1.8 & 28.6±1.4 & 27.4±1.2 & 25.4±1.3 & 22.2±1.3 & 16.6±1.3 \\
\texttt{enc4L\_ch8\_aspp} & 4.4k & 30.4±2.8 & 30.4±2.7 & 30.4±2.7 & 30.3±2.6 & 29.9±2.3 & 29.2±1.9 & 28.2±1.5 & 27.1±1.2 & 25.1±1.2 & 21.8±1.1 & 16.7±0.5 \\
\texttt{enc8L\_ch8\_aspp} & 5.4k & 28.5±4.8 & 28.5±4.6 & 28.5±4.6 & 28.4±4.5 & 28.2±4.4 & 27.8±4.1 & 27.1±3.6 & 26.3±3.1 & 24.6±2.1 & 21.8±1.2 & 17.0±0.8 \\
\texttt{enc1L\_ch16\_aspp} & 11.4k & 31.5±2.3 & 31.5±2.2 & 31.5±2.1 & 31.2±2.0 & 30.5±1.6 & 29.3±1.2 & 27.7±0.9 & 26.0±1.1 & 23.4±1.6 & 19.9±1.7 & 14.9±1.0 \\
\texttt{enc2L\_ch16\_aspp} & 12.0k & 31.7±2.1 & 31.6±2.0 & 31.6±2.0 & 31.5±1.9 & \textbf{31.2±1.8} & 30.4±1.5 & 29.3±1.2 & 28.0±0.9 & 25.5±1.0 & 21.6±1.0 & 16.1±0.5 \\
\texttt{enc4L\_ch16\_aspp} & 13.2k & 30.2±2.3 & 30.2±2.2 & 30.2±2.2 & 30.2±2.1 & 30.0±2.1 & 29.6±1.9 & 28.9±1.7 & 28.0±1.4 & 26.3±1.2 & 23.0±1.2 & 17.5±0.7 \\
\texttt{enc8L\_ch16\_aspp} & 15.6k & 30.5±2.5 & 30.5±2.4 & 30.5±2.3 & 30.4±2.3 & 30.2±2.2 & 29.7±2.0 & 28.9±1.7 & 27.8±1.3 & 25.7±1.1 & 22.0±1.0 & 16.6±0.8 \\
\texttt{enc1L\_ch48\_aspp} & 85.1k & 32.2±2.5 & 32.2±2.4 & 32.1±2.3 & 31.3±1.9 & 30.5±1.8 & 29.6±1.5 & 28.1±1.1 & 26.1±1.5 & 22.7±2.2 & 18.6±2.0 & 14.0±1.6 \\
\texttt{enc2L\_ch48\_aspp} & 88.8k & 31.2±2.6 & 31.2±2.5 & 31.1±2.5 & 31.0±2.3 & 30.5±2.0 & 29.8±1.7 & 29.0±1.4 & 28.1±1.4 & 26.1±1.1 & 22.8±0.7 & 18.0±1.0 \\
\texttt{enc4L\_ch48\_aspp} & 96.7k & 31.0±2.2 & 31.0±2.0 & 30.9±2.0 & 30.9±2.0 & 30.7±1.9 & 30.4±1.8 & 29.8±1.5 & 28.9±1.3 & 27.0±1.2 & 23.5±1.0 & 17.6±0.7 \\
\texttt{enc8L\_ch48\_aspp} & 111.3k & 31.3±2.0 & 31.3±1.9 & 31.3±1.9 & 31.2±1.9 & 30.9±1.7 & 30.4±1.6 & 29.8±1.5 & 28.8±1.3 & 27.0±1.3 & \textbf{23.7±1.1} & 17.8±0.5 \\
\texttt{enc1L\_ch96\_aspp} & 326.2k & \textbf{33.1±3.1} & \textbf{33.1±2.9} & \textbf{33.0±2.8} & \textbf{31.9±2.1} & 30.8±2.1 & 30.0±1.8 & 26.8±2.2 & 22.5±3.6 & 17.6±3.8 & 13.4±3.4 & 9.5±2.7 \\
\texttt{enc2L\_ch96\_aspp} & 337.9k & 32.4±2.9 & 32.4±2.7 & 32.3±2.7 & 31.7±2.4 & 31.2±2.3 & \textbf{30.7±2.1} & 29.8±1.6 & 28.3±1.5 & 25.8±2.3 & 22.9±2.4 & \textbf{18.5±1.0} \\
\texttt{enc4L\_ch96\_aspp} & 365.2k & 31.6±2.5 & 31.6±2.3 & 31.5±2.3 & 31.2±2.2 & 30.8±1.9 & 30.4±1.8 & 29.9±1.7 & \textbf{29.3±1.6} & 27.3±1.6 & 23.0±1.4 & 17.0±0.4 \\
\texttt{enc8L\_ch96\_aspp} & 415.4k & 31.2±1.8 & 31.2±1.7 & 31.1±1.7 & 31.0±1.6 & 30.7±1.5 & 30.4±1.5 & \textbf{29.9±1.4} & 29.2±1.2 & \textbf{27.3±1.3} & 23.1±0.8 & 17.8±1.0 \\
\texttt{unet\_ch8} & 1.9M & 25.9±1.7 & 25.9±1.6 & 25.9±1.6 & 25.9±1.6 & 25.7±1.6 & 25.7±1.4 & 25.2±1.3 & 24.4±1.4 & 22.3±1.7 & 19.6±2.4 & 14.7±1.7 \\
\texttt{unet\_ch16} & 1.9M & 26.3±1.9 & 26.3±1.8 & 26.2±1.8 & 26.0±1.7 & 25.9±1.6 & 25.8±1.6 & 24.6±1.1 & 23.5±1.2 & 23.3±3.3 & 20.9±3.7 & 16.0±3.2 \\
\texttt{enc1L\_ch8\_unet} & 1.9M & 26.0±2.0 & 26.0±1.9 & 26.0±1.9 & 25.9±1.8 & 25.9±1.8 & 25.9±1.8 & 25.3±1.3 & 24.4±1.1 & 22.7±1.6 & 19.1±2.5 & 13.9±2.6 \\
\texttt{enc2L\_ch8\_unet} & 1.9M & 25.8±1.8 & 25.8±1.7 & 25.8±1.7 & 25.8±1.6 & 25.7±1.6 & 25.6±1.5 & 25.3±1.2 & 24.8±1.1 & 23.3±1.1 & 20.2±1.0 & 15.4±0.4 \\
\texttt{enc4L\_ch8\_unet} & 1.9M & 23.0±1.8 & 23.0±1.7 & 23.0±1.7 & 23.0±1.7 & 23.0±1.7 & 23.0±1.7 & 22.9±1.7 & 22.8±1.6 & 22.5±1.4 & 21.2±1.1 & 17.1±1.4 \\
\texttt{enc8L\_ch8\_unet} & 1.9M & 22.7±1.6 & 22.7±1.5 & 22.7±1.5 & 22.7±1.5 & 22.7±1.5 & 22.7±1.5 & 22.7±1.5 & 22.7±1.5 & 22.5±1.5 & 21.4±1.2 & 17.5±0.7 \\
\texttt{enc1L\_ch16\_unet} & 1.9M & 26.0±2.0 & 26.0±1.9 & 26.0±1.9 & 25.8±1.7 & 25.8±1.8 & 25.8±1.6 & 24.9±1.3 & 23.9±1.3 & 21.9±1.5 & 18.9±1.6 & 13.4±1.2 \\
\texttt{unet\_ch48} & 1.9M & 26.7±2.1 & 26.7±2.0 & 26.7±2.0 & 26.4±1.8 & 26.3±1.7 & 26.2±1.6 & 25.1±1.1 & 24.1±0.8 & 23.0±1.5 & 21.3±1.5 & 17.6±2.4 \\
\texttt{enc2L\_ch16\_unet} & 1.9M & 26.1±1.8 & 26.1±1.7 & 26.1±1.7 & 26.1±1.7 & 26.0±1.7 & 26.0±1.6 & 25.6±1.2 & 24.9±0.9 & 22.9±1.1 & 19.9±1.0 & 14.7±0.5 \\
\texttt{enc4L\_ch16\_unet} & 1.9M & 25.3±1.7 & 25.3±1.6 & 25.4±1.6 & 25.4±1.6 & 25.4±1.6 & 25.4±1.6 & 25.3±1.4 & 24.9±1.2 & 23.9±1.0 & 21.4±0.5 & 16.7±0.6 \\
\texttt{enc8L\_ch16\_unet} & 1.9M & 24.6±1.3 & 24.6±1.2 & 24.6±1.2 & 24.6±1.2 & 24.6±1.2 & 24.5±1.2 & 24.5±1.2 & 24.4±1.1 & 23.9±1.0 & 21.8±0.5 & 17.2±0.6 \\
\texttt{unet\_ch96} & 1.9M & 26.4±2.1 & 26.4±2.0 & 26.4±1.9 & 26.1±1.7 & 26.0±1.5 & 25.8±1.5 & 25.0±1.1 & 23.7±1.2 & 22.3±1.3 & 20.6±1.9 & 16.1±2.4 \\
\texttt{enc1L\_ch48\_unet} & 1.9M & 26.2±1.7 & 26.2±1.6 & 26.1±1.5 & 25.9±1.4 & 25.7±1.3 & 25.9±1.4 & 25.2±1.3 & 24.2±1.5 & 22.5±2.0 & 19.3±2.1 & 15.0±2.1 \\
\texttt{enc2L\_ch48\_unet} & 2.0M & 25.9±1.7 & 25.9±1.6 & 25.9±1.6 & 25.8±1.6 & 25.7±1.5 & 25.7±1.5 & 25.2±1.2 & 24.6±1.2 & 23.6±1.8 & 21.0±3.0 & 15.7±2.8 \\
\texttt{enc4L\_ch48\_unet} & 2.0M & 25.6±1.6 & 25.6±1.5 & 25.6±1.5 & 25.6±1.5 & 25.5±1.4 & 25.5±1.4 & 25.4±1.4 & 25.1±1.3 & 23.5±1.3 & 20.0±1.1 & 15.0±0.6 \\
\texttt{enc1L\_ch96\_unet} & 2.0M & 26.2±1.9 & 26.2±1.8 & 26.2±1.8 & 26.0±1.7 & 25.7±1.5 & 25.8±1.6 & 24.9±1.2 & 23.7±1.4 & 22.1±1.8 & 19.9±1.9 & 14.9±1.3 \\
\texttt{enc8L\_ch48\_unet} & 2.0M & 24.8±1.6 & 24.8±1.5 & 24.8±1.5 & 24.8±1.5 & 24.8±1.4 & 24.7±1.4 & 24.7±1.3 & 24.5±1.2 & 23.8±0.9 & 21.6±0.6 & 16.7±1.1 \\
\texttt{enc2L\_ch96\_unet} & 2.0M & 26.5±1.2 & 26.5±1.1 & 26.5±1.1 & 26.5±1.1 & 26.5±1.2 & 26.4±1.3 & 25.8±1.0 & 24.5±0.9 & 22.4±2.1 & 18.7±2.4 & 13.3±1.8 \\
\texttt{enc4L\_ch96\_unet} & 2.0M & 25.8±1.9 & 25.8±1.8 & 25.8±1.8 & 25.8±1.7 & 25.7±1.7 & 25.6±1.7 & 25.4±1.5 & 24.8±1.3 & 23.4±1.4 & 20.5±1.0 & 14.6±0.9 \\
\texttt{enc8L\_ch96\_unet} & 2.1M & 25.0±1.7 & 25.0±1.6 & 25.0±1.6 & 25.0±1.6 & 25.0±1.6 & 24.9±1.5 & 24.8±1.5 & 24.7±1.4 & 24.1±1.0 & 21.7±0.7 & 16.9±0.9 \\

\midrule \noalign{\vspace{-0.2em}}

\multicolumn{13}{c}{\textbf{Denoised ETD Reconstructions SSIM Mean \& Std. Dev. [\%]}} \\[-0.2em]
\midrule
\texttt{enc1L\_ch8\_aspp} & 3.8k & 74.8±7.4 & 74.8±7.1 & 74.7±7.0 & 74.1±6.8 & 72.1±6.5 & 67.9±7.1 & 60.5±9.6 & 48.8±14.1 & 37.1±18.9 & 29.3±19.2 & 22.1±15.8 \\
\texttt{enc2L\_ch8\_aspp} & 4.0k & 77.4±13.3 & 77.4±12.7 & 77.3±12.6 & 76.5±12.4 & 74.0±11.5 & 69.0±10.0 & 61.7±8.5 & 53.6±7.9 & 42.5±8.4 & 31.3±9.1 & 18.4±9.5 \\
\texttt{enc4L\_ch8\_aspp} & 4.4k & 77.6±7.6 & 77.6±7.3 & 77.5±7.2 & 76.8±7.0 & 74.5±6.5 & 69.8±6.2 & 62.7±6.6 & 54.5±7.4 & 42.7±7.6 & 30.7±6.7 & 17.6±4.7 \\
\texttt{enc8L\_ch8\_aspp} & 5.4k & 73.8±9.8 & 73.8±9.3 & 73.7±9.3 & 73.3±9.2 & 72.1±8.7 & 69.4±7.9 & 65.0±7.2 & 59.3±7.2 & 50.1±8.4 & 39.3±9.5 & 25.1±8.3 \\
\texttt{enc1L\_ch16\_aspp} & 11.4k & 80.9±6.7 & 80.9±6.3 & 80.7±6.3 & 79.0±6.1 & 74.4±5.9 & 66.3±6.3 & 55.6±7.5 & 45.1±8.6 & 32.3±8.9 & 21.1±7.3 & 10.1±3.5 \\
\texttt{enc2L\_ch16\_aspp} & 12.0k & 79.6±7.5 & 79.6±7.2 & 79.5±7.1 & 78.9±7.1 & 77.0±6.9 & 72.9±6.5 & 66.4±6.2 & 58.2±6.2 & 45.3±6.4 & 31.2±5.2 & 15.8±2.2 \\
\texttt{enc4L\_ch16\_aspp} & 13.2k & 77.0±9.1 & 77.0±8.6 & 76.9±8.6 & 76.6±8.6 & 75.4±8.4 & 72.8±8.0 & 68.4±7.7 & 62.7±7.8 & 53.1±8.3 & 41.3±7.2 & 26.0±4.5 \\
\texttt{enc8L\_ch16\_aspp} & 15.6k & 76.2±9.2 & 76.2±8.7 & 76.2±8.7 & 75.8±8.6 & 74.5±8.3 & 71.7±7.8 & 67.0±7.2 & 60.7±7.1 & 49.8±7.2 & 36.7±6.5 & 22.0±6.4 \\
\texttt{enc1L\_ch48\_aspp} & 85.1k & 87.2±6.0 & 87.1±5.7 & 86.2±5.4 & 80.9±4.6 & 73.1±5.6 & 67.2±6.5 & 60.0±6.8 & 51.8±8.0 & 40.6±9.9 & 29.4±9.7 & 17.8±8.4 \\
\texttt{enc2L\_ch48\_aspp} & 88.8k & 80.0±8.0 & 79.9±7.6 & 79.7±7.5 & 78.2±7.2 & 74.8±6.5 & 70.4±6.8 & 65.2±7.9 & 59.6±8.9 & 51.2±9.3 & 40.6±8.3 & 25.5±5.9 \\
\texttt{enc4L\_ch48\_aspp} & 96.7k & 76.6±9.1 & 76.6±8.7 & 76.6±8.7 & 76.3±8.6 & 75.4±8.4 & 73.6±8.0 & 70.6±7.4 & 66.4±7.0 & 58.4±6.9 & 47.3±6.8 & 31.5±7.7 \\
\texttt{enc8L\_ch48\_aspp} & 111.3k & 76.8±8.1 & 76.8±7.7 & 76.7±7.7 & 76.1±7.6 & 74.6±7.4 & 72.0±7.3 & 68.8±7.0 & 64.2±6.8 & 55.7±6.8 & 44.3±6.9 & 26.3±4.0 \\
\texttt{enc1L\_ch96\_aspp} & 326.2k & \textbf{89.6±4.0} & \textbf{89.6±3.8} & \textbf{88.6±3.6} & 82.6±3.6 & 74.5±6.0 & 69.4±6.7 & 61.2±6.8 & 50.8±7.8 & 36.7±8.3 & 24.9±7.2 & 14.2±4.9 \\
\texttt{enc2L\_ch96\_aspp} & 337.9k & 84.9±4.9 & 84.9±4.6 & 84.4±4.6 & 81.1±4.9 & 76.3±6.6 & 74.0±7.4 & 70.9±7.5 & 66.4±7.4 & 58.0±7.6 & 47.7±7.5 & 34.7±5.8 \\
\texttt{enc4L\_ch96\_aspp} & 365.2k & 81.0±6.4 & 81.0±6.1 & 80.7±6.2 & 79.1±6.3 & 76.4±6.8 & 74.2±7.5 & 71.5±8.0 & 68.2±8.5 & 62.7±9.4 & 54.8±9.3 & 39.6±7.3 \\
\texttt{enc8L\_ch96\_aspp} & 415.4k & 77.5±8.8 & 77.5±8.4 & 77.4±8.4 & 76.4±8.3 & 74.5±8.2 & 72.8±8.3 & 70.7±8.4 & 66.9±8.3 & 57.2±8.5 & 42.6±6.7 & 27.1±7.0 \\
\texttt{unet\_ch8} & 1.9M & 81.2±8.5 & 81.2±8.1 & 80.9±7.9 & 78.9±7.0 & 75.5±7.5 & 73.8±8.4 & 72.2±8.7 & 69.8±8.7 & 64.8±8.5 & 58.9±8.0 & 48.6±7.9 \\
\texttt{unet\_ch16} & 1.9M & 87.2±3.5 & 87.2±3.4 & 86.6±3.3 & \textbf{82.9±3.7} & 77.0±6.7 & 74.7±7.7 & 72.8±8.0 & 70.2±8.5 & 64.7±9.1 & 57.3±10.5 & 46.5±10.0 \\
\texttt{enc1L\_ch8\_unet} & 1.9M & 80.7±6.3 & 80.7±6.0 & 80.5±6.0 & 78.9±6.2 & 76.2±7.2 & 74.2±8.0 & 72.3±8.4 & 69.7±8.7 & 63.4±9.7 & 52.3±14.6 & 38.8±16.7 \\
\texttt{enc2L\_ch8\_unet} & 1.9M & 79.6±6.2 & 79.6±5.9 & 79.5±5.8 & 78.8±5.7 & \textbf{77.5±5.6} & \textbf{76.2±5.4} & \textbf{74.9±5.3} & \textbf{73.4±5.3} & \textbf{70.4±5.1} & 64.1±4.1 & 52.5±4.3 \\
\texttt{enc4L\_ch8\_unet} & 1.9M & 69.2±13.5 & 69.2±12.9 & 69.2±12.9 & 69.1±12.8 & 68.9±12.8 & 68.6±12.6 & 68.2±12.5 & 67.6±12.3 & 65.7±11.9 & 62.0±11.4 & 54.3±10.4 \\
\texttt{enc8L\_ch8\_unet} & 1.9M & 67.7±10.6 & 67.7±10.1 & 67.7±10.1 & 67.7±10.1 & 67.5±10.1 & 67.3±10.1 & 67.0±10.0 & 66.5±10.0 & 65.4±10.0 & 63.4±9.9 & \textbf{58.6±9.8} \\
\texttt{enc1L\_ch16\_unet} & 1.9M & 83.4±6.2 & 83.4±5.9 & 82.9±5.9 & 80.0±6.0 & 76.1±7.7 & 74.3±8.2 & 72.6±8.4 & 70.5±8.2 & 66.0±7.6 & 58.6±7.4 & 44.6±7.7 \\
\texttt{unet\_ch48} & 1.9M & 86.4±4.0 & 86.3±3.7 & 85.8±3.8 & 82.0±4.6 & 76.5±7.9 & 74.0±9.0 & 72.1±9.1 & 69.7±9.0 & 65.3±9.0 & 60.8±10.2 & 51.4±11.9 \\
\texttt{enc2L\_ch16\_unet} & 1.9M & 79.1±7.2 & 79.1±6.9 & 78.9±6.9 & 77.8±6.9 & 76.0±7.2 & 74.6±7.5 & 73.1±7.8 & 71.1±8.0 & 66.6±8.0 & 59.5±9.2 & 46.9±9.3 \\
\texttt{enc4L\_ch16\_unet} & 1.9M & 74.2±9.8 & 74.2±9.4 & 74.1±9.4 & 73.8±9.3 & 73.2±9.3 & 72.5±9.4 & 71.5±9.4 & 70.3±9.3 & 67.4±9.2 & 61.8±8.8 & 50.3±9.9 \\
\texttt{enc8L\_ch16\_unet} & 1.9M & 71.7±12.5 & 71.7±11.9 & 71.6±11.9 & 71.5±11.8 & 71.1±11.7 & 70.6±11.5 & 70.1±11.4 & 69.4±11.2 & 67.2±10.8 & 62.5±9.5 & 53.6±8.2 \\
\texttt{unet\_ch96} & 1.9M & 87.9±3.3 & 87.9±3.2 & 87.3±3.1 & 82.7±3.9 & 76.8±7.2 & 74.5±7.9 & 72.8±8.2 & 70.3±8.5 & 66.3±8.8 & 61.9±8.8 & 51.8±8.6 \\
\texttt{enc1L\_ch48\_unet} & 1.9M & 86.7±4.8 & 86.7±4.6 & 86.0±4.5 & 81.6±4.8 & 76.7±6.8 & 74.6±7.8 & 72.7±8.0 & 70.2±8.2 & 65.4±9.1 & 56.9±9.7 & 43.2±8.5 \\
\texttt{enc2L\_ch48\_unet} & 2.0M & 80.6±6.6 & 80.6±6.2 & 80.4±6.2 & 78.8±6.3 & 76.3±7.0 & 74.3±8.3 & 72.6±9.3 & 70.5±9.7 & 66.4±9.7 & 60.3±10.8 & 49.2±15.0 \\
\texttt{enc4L\_ch48\_unet} & 2.0M & 75.4±10.7 & 75.4±10.2 & 75.3±10.2 & 74.8±10.1 & 73.9±10.0 & 72.9±9.9 & 71.9±10.0 & 70.7±9.9 & 67.5±9.4 & 61.4±8.2 & 51.0±7.7 \\
\texttt{enc1L\_ch96\_unet} & 2.0M & 86.7±3.7 & 86.7±3.5 & 86.1±3.6 & 82.2±4.0 & 77.2±6.5 & 74.8±7.6 & 72.8±8.0 & 70.5±8.2 & 65.0±8.3 & 57.2±8.0 & 43.2±6.8 \\
\texttt{enc8L\_ch48\_unet} & 2.0M & 71.4±11.7 & 71.4±11.1 & 71.4±11.1 & 71.3±11.1 & 71.0±11.0 & 70.6±11.0 & 70.0±10.8 & 69.2±10.7 & 67.4±10.4 & 63.7±9.8 & 53.5±7.3 \\
\texttt{enc2L\_ch96\_unet} & 2.0M & 78.7±7.1 & 78.7±6.6 & 78.4±6.6 & 76.5±6.6 & 73.7±7.6 & 71.7±8.6 & 70.0±8.7 & 67.9±8.2 & 62.5±7.8 & 52.5±7.9 & 37.4±6.4 \\
\texttt{enc4L\_ch96\_unet} & 2.0M & 76.8±6.9 & 76.8±6.6 & 76.7±6.6 & 76.0±7.0 & 74.6±7.7 & 73.2±8.3 & 72.1±8.5 & 70.6±8.5 & 66.7±8.1 & 59.0±7.0 & 44.2±9.3 \\
\texttt{enc8L\_ch96\_unet} & 2.1M & 71.2±12.8 & 71.2±12.2 & 71.2±12.2 & 71.0±12.1 & 70.7±12.0 & 70.3±11.9 & 69.9±11.8 & 69.4±11.6 & 68.3±11.3 & \textbf{65.4±10.3} & 58.2±8.3 \\
\noalign{\vspace{-0.2em}}
\bottomrule
\end{tabular*}
\vspace{-0.9em}
\caption{\textbf{Denoising performance statistics of all architectural variants} after noise-isolation fine-tuning per noise level $\sigma$, aggregated across evaluation folds for the ETD detector channel reconstructions (extends \cref{tab:abl_psnr}).}
\vspace{-1.0em}
\label{tab:abl_psnr_ssim_all_ETD}
\end{table*}

\begin{table*}[t]
\centering
\scriptsize
\setlength{\tabcolsep}{3.0pt}
\begin{tabular*}{1.0\textwidth}{@{\extracolsep{\fill}} l l c c c c c c c c c c c @{}}
\toprule
\noalign{\vspace{-0.2em}}
\textbf{Architecture} & \textbf{Params} & \textbf{$\mathbf{\sigma}$=\,0.0} & \textbf{0.002} & \textbf{0.021} & \textbf{0.059} & \textbf{0.117} & \textbf{0.193} & \textbf{0.288} & \textbf{0.402} & \textbf{0.609} & \textbf{0.951} & \textbf{2.0} \\
\noalign{\vspace{-0.2em}}
\midrule \noalign{\vspace{-0.2em}}

\multicolumn{13}{c}{\textbf{Denoised T1 Reconstructions PSNR Mean \& Std. Dev. [dB]}} \\[-0.2em]
\midrule
\texttt{enc1L\_ch8\_aspp} & 3.8k & 23.7±3.1 & 23.7±2.9 & 23.7±2.9 & 23.7±2.9 & 23.7±2.8 & 23.7±2.7 & 23.6±2.3 & 23.5±1.9 & 22.9±1.4 & 21.9±1.2 & 19.2±1.8 \\
\texttt{enc2L\_ch8\_aspp} & 4.0k & 28.2±3.2 & 28.2±3.0 & 28.1±3.0 & 28.1±3.0 & 27.9±2.8 & 27.5±2.6 & 26.9±2.2 & 26.2±1.8 & 24.8±1.3 & 22.5±1.0 & 19.0±1.8 \\
\texttt{enc4L\_ch8\_aspp} & 4.4k & 28.7±2.5 & 28.7±2.3 & 28.7±2.3 & 28.7±2.3 & 28.5±2.2 & 28.1±2.1 & 27.4±2.0 & 26.5±1.9 & 24.8±1.7 & 22.2±1.3 & 18.8±1.3 \\
\texttt{enc8L\_ch8\_aspp} & 5.4k & 28.1±2.6 & 28.1±2.5 & 28.1±2.5 & 28.0±2.4 & 27.9±2.3 & 27.5±2.0 & 27.0±1.6 & 26.3±1.3 & 24.9±1.1 & 22.5±0.7 & 19.1±1.4 \\
\texttt{enc1L\_ch16\_aspp} & 11.4k & 27.9±1.4 & 27.9±1.3 & 27.9±1.3 & 27.9±1.3 & 27.8±1.2 & 27.6±1.1 & 27.1±1.0 & 26.4±0.8 & 24.9±0.7 & 22.4±0.9 & 18.9±1.6 \\
\texttt{enc2L\_ch16\_aspp} & 12.0k & 29.2±1.6 & 29.2±1.6 & 29.2±1.6 & 29.2±1.5 & 29.0±1.5 & 28.7±1.3 & 28.1±1.1 & 27.3±0.8 & 25.5±0.6 & 22.8±0.9 & 19.1±1.8 \\
\texttt{enc4L\_ch16\_aspp} & 13.2k & 29.7±1.5 & 29.7±1.4 & 29.7±1.4 & 29.6±1.4 & 29.4±1.3 & 29.0±1.2 & 28.3±1.0 & 27.3±0.7 & 25.5±0.6 & 22.8±0.6 & 19.1±1.5 \\
\texttt{enc8L\_ch16\_aspp} & 15.6k & 26.3±3.9 & 26.3±3.7 & 26.3±3.7 & 26.3±3.7 & 26.2±3.6 & 26.1±3.4 & 25.8±3.2 & 25.4±2.8 & 24.5±2.2 & 22.5±1.5 & 19.2±1.9 \\
\texttt{enc1L\_ch48\_aspp} & 85.1k & 30.7±2.8 & 30.7±2.7 & 30.6±2.6 & 30.1±2.2 & 29.2±1.9 & 28.4±1.8 & 27.5±1.3 & 26.3±0.9 & 23.8±0.8 & 20.5±1.5 & 16.9±2.2 \\
\texttt{enc2L\_ch48\_aspp} & 88.8k & 29.0±1.3 & 29.0±1.2 & 29.0±1.2 & 29.0±1.2 & 29.0±1.2 & 28.9±1.2 & 28.7±1.1 & 28.1±0.9 & 26.4±0.7 & 23.4±1.0 & 19.7±1.9 \\
\texttt{enc4L\_ch48\_aspp} & 96.7k & 30.2±1.8 & 30.2±1.7 & 30.2±1.7 & 30.2±1.7 & 30.0±1.6 & 29.8±1.4 & 29.2±1.2 & 28.4±1.1 & 26.6±0.9 & \textbf{23.8±0.9} & \textbf{19.7±1.3} \\
\texttt{enc8L\_ch48\_aspp} & 111.3k & 30.6±2.1 & 30.6±2.0 & 30.6±2.0 & 30.5±2.0 & 30.3±1.8 & 29.7±1.6 & 29.0±1.3 & 27.9±1.1 & 25.8±0.9 & 22.6±0.4 & 18.6±1.5 \\
\texttt{enc1L\_ch96\_aspp} & 326.2k & \textbf{31.7±2.4} & \textbf{31.7±2.3} & \textbf{31.6±2.2} & \textbf{30.9±1.9} & 29.6±1.6 & 29.1±1.6 & 27.5±1.3 & 24.9±1.5 & 21.3±2.1 & 17.8±2.7 & 14.5±3.5 \\
\texttt{enc2L\_ch96\_aspp} & 337.9k & 30.8±1.7 & 30.8±1.6 & 30.8±1.6 & 30.6±1.6 & 30.0±1.5 & 29.6±1.5 & 29.1±1.6 & 28.2±1.7 & 25.5±1.4 & 21.8±2.1 & 17.6±2.9 \\
\texttt{enc4L\_ch96\_aspp} & 365.2k & 30.8±2.2 & 30.8±2.1 & 30.8±2.1 & 30.7±2.0 & \textbf{30.4±1.9} & \textbf{30.1±1.8} & \textbf{29.7±1.8} & \textbf{29.0±1.7} & \textbf{27.2±1.3} & 23.6±0.7 & 19.2±1.5 \\
\texttt{enc8L\_ch96\_aspp} & 415.4k & 30.8±2.2 & 30.8±2.0 & 30.7±2.0 & 30.6±1.9 & 30.3±1.8 & 29.9±1.7 & 29.3±1.4 & 28.2±1.1 & 25.9±1.1 & 22.8±1.2 & 19.0±1.6 \\
\texttt{unet\_ch8} & 1.9M & 23.8±1.9 & 23.8±1.8 & 23.8±1.8 & 23.8±1.8 & 23.8±1.8 & 23.7±1.5 & 23.3±1.5 & 22.9±1.4 & 21.7±1.4 & 19.5±0.8 & 15.5±1.8 \\
\texttt{unet\_ch16} & 1.9M & 23.9±1.8 & 23.9±1.7 & 23.9±1.7 & 23.8±1.4 & 23.6±1.4 & 23.6±1.2 & 22.9±1.2 & 22.2±1.6 & 21.9±2.1 & 21.2±3.0 & 19.3±2.8 \\
\texttt{enc1L\_ch8\_unet} & 1.9M & 23.6±1.7 & 23.6±1.6 & 23.5±1.6 & 23.5±1.6 & 23.3±1.6 & 23.4±1.5 & 23.3±1.5 & 23.2±1.4 & 22.6±0.8 & 20.3±1.7 & 16.7±3.1 \\
\texttt{enc2L\_ch8\_unet} & 1.9M & 23.9±1.9 & 23.9±1.8 & 23.9±1.8 & 23.8±1.8 & 23.7±1.8 & 23.6±1.7 & 23.2±1.4 & 22.9±1.2 & 22.1±1.1 & 20.4±1.5 & 17.9±1.7 \\
\texttt{enc4L\_ch8\_unet} & 1.9M & 23.4±1.7 & 23.4±1.6 & 23.4±1.6 & 23.4±1.6 & 23.4±1.6 & 23.4±1.6 & 23.3±1.6 & 23.2±1.6 & 22.7±1.6 & 21.5±1.7 & 18.9±2.1 \\
\texttt{enc8L\_ch8\_unet} & 1.9M & 23.0±1.7 & 23.0±1.6 & 22.9±1.6 & 22.9±1.6 & 22.9±1.6 & 22.9±1.6 & 22.9±1.6 & 22.9±1.6 & 22.5±1.5 & 21.2±1.6 & 18.3±2.0 \\
\texttt{enc1L\_ch16\_unet} & 1.9M & 24.1±2.0 & 24.1±1.9 & 24.1±1.9 & 24.1±1.8 & 23.9±1.8 & 23.9±1.7 & 23.4±1.4 & 23.3±1.6 & 22.1±1.3 & 20.1±0.8 & 16.4±2.1 \\
\texttt{unet\_ch48} & 1.9M & 24.6±2.2 & 24.6±2.1 & 24.6±2.1 & 24.4±2.0 & 24.3±2.0 & 24.2±1.7 & 23.6±1.6 & 23.3±1.3 & 22.5±1.4 & 20.2±1.3 & 17.7±1.9 \\
\texttt{enc2L\_ch16\_unet} & 1.9M & 24.0±1.8 & 24.0±1.8 & 24.0±1.8 & 24.0±1.8 & 24.0±1.7 & 23.9±1.6 & 23.6±1.4 & 23.3±1.4 & 22.8±1.5 & 20.8±1.1 & 17.4±1.7 \\
\texttt{enc4L\_ch16\_unet} & 1.9M & 23.5±1.7 & 23.5±1.6 & 23.5±1.6 & 23.5±1.5 & 23.5±1.5 & 23.5±1.4 & 23.3±1.3 & 23.2±1.3 & 22.7±1.3 & 21.1±1.5 & 18.3±2.1 \\
\texttt{enc8L\_ch16\_unet} & 1.9M & 22.9±1.7 & 22.9±1.7 & 22.9±1.7 & 22.9±1.7 & 22.9±1.6 & 23.0±1.6 & 23.0±1.7 & 22.9±1.7 & 22.5±1.6 & 21.1±1.4 & 18.6±1.8 \\
\texttt{unet\_ch96} & 1.9M & 24.2±2.0 & 24.2±1.9 & 24.2±1.9 & 23.9±1.8 & 23.7±1.6 & 23.8±1.4 & 23.4±1.3 & 22.9±1.4 & 21.5±1.3 & 19.9±1.4 & 18.1±1.7 \\
\texttt{enc1L\_ch48\_unet} & 1.9M & 23.9±1.8 & 23.9±1.7 & 23.9±1.7 & 23.7±1.6 & 23.6±1.4 & 23.5±1.4 & 23.2±1.2 & 22.9±1.0 & 22.4±1.4 & 20.8±1.4 & 19.0±1.8 \\
\texttt{enc2L\_ch48\_unet} & 2.0M & 24.0±1.7 & 24.0±1.6 & 23.9±1.6 & 23.9±1.6 & 23.7±1.5 & 23.7±1.5 & 23.6±1.2 & 23.1±1.7 & 22.1±1.7 & 20.6±1.9 & 18.1±1.8 \\
\texttt{enc4L\_ch48\_unet} & 2.0M & 23.4±1.6 & 23.4±1.5 & 23.4±1.5 & 23.4±1.5 & 23.4±1.4 & 23.3±1.3 & 23.3±1.2 & 23.4±1.1 & 22.9±0.9 & 20.5±1.0 & 16.8±1.6 \\
\texttt{enc1L\_ch96\_unet} & 2.0M & 23.8±1.8 & 23.8±1.7 & 23.8±1.7 & 23.7±1.7 & 23.5±1.5 & 23.5±1.4 & 23.3±1.2 & 22.7±1.0 & 22.6±1.4 & 21.6±1.5 & 18.6±1.4 \\
\texttt{enc8L\_ch48\_unet} & 2.0M & 22.8±1.3 & 22.8±1.2 & 22.8±1.2 & 22.8±1.2 & 22.8±1.2 & 22.8±1.2 & 22.7±1.2 & 22.6±1.2 & 22.1±1.0 & 21.0±1.2 & 18.8±1.9 \\
\texttt{enc2L\_ch96\_unet} & 2.0M & 24.4±1.7 & 24.4±1.6 & 24.4±1.6 & 24.4±1.6 & 24.4±1.6 & 24.1±1.6 & 23.9±1.5 & 23.9±1.4 & 22.6±1.5 & 19.9±1.3 & 16.3±1.6 \\
\texttt{enc4L\_ch96\_unet} & 2.0M & 23.7±2.0 & 23.7±2.0 & 23.7±1.9 & 23.6±1.9 & 23.6±1.8 & 23.4±1.6 & 23.2±1.5 & 23.0±1.3 & 22.6±1.4 & 21.9±1.7 & 18.4±1.4 \\
\texttt{enc8L\_ch96\_unet} & 2.1M & 22.2±1.5 & 22.2±1.4 & 22.2±1.4 & 22.2±1.4 & 22.2±1.4 & 22.2±1.4 & 22.1±1.4 & 22.1±1.3 & 21.8±1.3 & 21.0±1.4 & 18.9±1.7 \\

\midrule \noalign{\vspace{-0.2em}}

\multicolumn{13}{c}{\textbf{Denoised T1 Reconstructions SSIM Mean \& Std. Dev. [\%]}} \\[-0.2em]
\midrule
\texttt{enc1L\_ch8\_aspp} & 3.8k & 64.2±11.0 & 64.2±10.5 & 64.2±10.5 & 64.0±10.5 & 63.2±10.5 & 61.6±10.8 & 58.8±11.7 & 53.6±13.7 & 47.0±15.6 & 43.3±17.6 & 43.4±19.5 \\
\texttt{enc2L\_ch8\_aspp} & 4.0k & 68.4±12.7 & 68.4±12.1 & 68.4±12.1 & 67.9±12.0 & 66.4±11.6 & 63.4±11.3 & 58.7±11.4 & 53.2±12.3 & 45.4±13.8 & 37.3±14.8 & 28.2±15.0 \\
\texttt{enc4L\_ch8\_aspp} & 4.4k & 69.2±13.3 & 69.2±12.7 & 69.2±12.6 & 68.5±12.2 & 66.5±11.2 & 62.4±9.6 & 56.3±8.5 & 49.3±9.0 & 40.0±10.1 & 31.4±10.1 & 22.6±8.6 \\
\texttt{enc8L\_ch8\_aspp} & 5.4k & 67.5±13.5 & 67.5±12.9 & 67.4±12.8 & 67.0±12.6 & 65.8±11.8 & 63.2±10.4 & 59.1±8.7 & 53.9±7.4 & 46.1±6.4 & 37.8±6.1 & 28.8±7.0 \\
\texttt{enc1L\_ch16\_aspp} & 11.4k & 68.1±11.7 & 68.1±11.1 & 68.0±11.1 & 67.5±11.0 & 66.1±10.7 & 63.3±10.3 & 58.7±10.1 & 53.0±10.2 & 44.3±10.7 & 35.4±10.1 & 25.6±7.8 \\
\texttt{enc2L\_ch16\_aspp} & 12.0k & 69.4±12.0 & 69.4±11.4 & 69.3±11.4 & 69.0±11.3 & 68.0±11.1 & 65.8±10.7 & 62.1±10.1 & 57.0±9.6 & 48.6±9.3 & 39.0±8.4 & 28.2±6.3 \\
\texttt{enc4L\_ch16\_aspp} & 13.2k & 70.0±11.4 & 70.0±10.9 & 69.9±10.8 & 69.5±10.7 & 68.1±10.4 & 65.1±9.8 & 60.2±8.9 & 54.0±8.2 & 44.7±7.5 & 35.0±5.3 & 24.8±3.6 \\
\texttt{enc8L\_ch16\_aspp} & 15.6k & 66.3±12.6 & 66.3±12.0 & 66.3±12.0 & 66.1±11.9 & 65.6±11.7 & 64.5±11.2 & 62.4±10.7 & 59.4±10.2 & 54.1±9.8 & 47.8±8.6 & 40.8±7.3 \\
\texttt{enc1L\_ch48\_aspp} & 85.1k & 81.1±8.3 & 81.1±7.9 & 80.2±7.7 & 75.0±7.1 & 66.4±8.2 & 60.8±9.3 & 55.2±9.4 & 48.9±9.2 & 40.0±9.3 & 31.5±9.6 & 22.9±10.4 \\
\texttt{enc2L\_ch48\_aspp} & 88.8k & 68.4±12.2 & 68.4±11.6 & 68.4±11.6 & 68.0±11.5 & 67.2±11.2 & 66.0±11.0 & 64.0±10.5 & 61.5±10.0 & 57.4±9.2 & 52.0±7.8 & 43.5±6.0 \\
\texttt{enc4L\_ch48\_aspp} & 96.7k & 69.0±12.0 & 69.0±11.5 & 69.0±11.4 & 68.7±11.3 & 68.0±11.0 & 66.6±10.4 & 64.2±9.7 & 61.0±9.3 & 55.2±9.3 & 48.1±9.2 & 39.0±9.6 \\
\texttt{enc8L\_ch48\_aspp} & 111.3k & 70.0±12.4 & 70.0±11.8 & 69.9±11.8 & 69.3±11.6 & 67.6±11.1 & 64.6±10.1 & 60.5±8.7 & 54.9±7.4 & 45.1±6.0 & 34.0±4.6 & 21.2±3.2 \\
\texttt{enc1L\_ch96\_aspp} & 326.2k & \textbf{83.3±7.2} & \textbf{83.3±6.9} & \textbf{82.3±6.8} & \textbf{76.6±6.8} & 66.7±9.6 & 61.7±9.9 & 55.6±9.0 & 48.8±7.8 & 38.8±6.4 & 29.6±6.2 & 21.1±6.5 \\
\texttt{enc2L\_ch96\_aspp} & 337.9k & 75.7±8.8 & 75.7±8.4 & 75.5±8.4 & 73.5±8.6 & 68.8±10.3 & 66.5±10.6 & 64.1±10.4 & 60.7±10.1 & 53.9±9.5 & 46.4±8.3 & 38.7±7.0 \\
\texttt{enc4L\_ch96\_aspp} & 365.2k & 71.7±11.2 & 71.7±10.6 & 71.6±10.6 & 70.7±10.6 & 69.0±10.8 & 67.6±10.9 & 66.0±10.8 & 64.0±10.5 & 60.3±10.0 & 55.3±9.0 & 46.7±6.4 \\
\texttt{enc8L\_ch96\_aspp} & 415.4k & 70.2±11.3 & 70.2±10.8 & 70.0±10.7 & 69.2±10.5 & 67.6±10.4 & 66.0±10.6 & 63.3±10.8 & 58.5±11.5 & 48.4±13.8 & 37.4±14.1 & 28.0±13.7 \\
\texttt{unet\_ch8} & 1.9M & 70.9±10.9 & 70.9±10.4 & 70.8±10.3 & 69.8±10.0 & 67.3±10.6 & 66.1±11.1 & 65.1±11.2 & 63.9±11.2 & 61.0±11.2 & 57.2±10.7 & 51.8±9.3 \\
\texttt{unet\_ch16} & 1.9M & 77.3±9.6 & 77.3±9.1 & 76.9±9.0 & 74.4±8.8 & 68.9±10.5 & 67.2±10.7 & 65.8±10.8 & 64.1±10.8 & 60.6±10.7 & 57.0±10.4 & 53.7±9.3 \\
\texttt{enc1L\_ch8\_unet} & 1.9M & 74.1±9.3 & 74.1±8.9 & 73.8±8.9 & 72.0±9.3 & 68.8±10.3 & 67.2±10.6 & 66.0±10.7 & 64.6±10.8 & 61.7±10.8 & 56.4±11.4 & 50.6±11.6 \\
\texttt{enc2L\_ch8\_unet} & 1.9M & 73.3±8.9 & 73.3±8.5 & 73.2±8.4 & 72.3±8.3 & \textbf{70.7±8.4} & \textbf{69.3±8.4} & \textbf{68.0±8.4} & \textbf{66.8±8.5} & \textbf{64.8±8.3} & \textbf{61.7±7.4} & 57.3±7.3 \\
\texttt{enc4L\_ch8\_unet} & 1.9M & 65.0±13.8 & 65.0±13.1 & 65.0±13.1 & 64.9±13.1 & 64.7±13.0 & 64.4±12.9 & 63.9±12.8 & 63.3±12.6 & 61.6±12.3 & 58.9±12.0 & 55.0±11.5 \\
\texttt{enc8L\_ch8\_unet} & 1.9M & 65.4±12.4 & 65.4±11.8 & 65.4±11.8 & 65.4±11.8 & 65.1±11.7 & 64.7±11.6 & 64.1±11.4 & 63.4±11.3 & 61.7±10.9 & 59.2±10.5 & 55.7±10.1 \\
\texttt{enc1L\_ch16\_unet} & 1.9M & 74.8±9.0 & 74.8±8.5 & 74.6±8.5 & 72.9±8.8 & 68.9±10.4 & 67.3±10.7 & 66.0±10.8 & 64.6±10.6 & 61.5±10.1 & 58.0±9.8 & 52.6±8.9 \\
\texttt{unet\_ch48} & 1.9M & 78.2±7.4 & 78.2±7.0 & 77.8±7.0 & 74.3±7.9 & 68.6±10.6 & 66.7±11.1 & 65.2±11.2 & 63.6±11.2 & 60.8±11.1 & 57.7±11.0 & 53.8±10.3 \\
\texttt{enc2L\_ch16\_unet} & 1.9M & 72.3±11.4 & 72.3±10.8 & 72.1±10.8 & 70.7±10.6 & 68.3±10.8 & 67.1±10.8 & 66.0±10.8 & 64.7±10.7 & 62.4±10.5 & 58.9±10.5 & 53.8±10.2 \\
\texttt{enc4L\_ch16\_unet} & 1.9M & 67.2±12.4 & 67.2±11.8 & 67.1±11.8 & 66.8±11.7 & 66.1±11.5 & 65.4±11.4 & 64.6±11.3 & 63.5±11.1 & 61.0±10.5 & 56.2±8.9 & 48.5±9.5 \\
\texttt{enc8L\_ch16\_unet} & 1.9M & 64.8±11.6 & 64.8±11.0 & 64.8±11.0 & 64.7±11.0 & 64.5±11.0 & 64.2±11.0 & 63.8±11.0 & 63.3±11.0 & 61.9±11.0 & 59.4±10.6 & 54.8±10.8 \\
\texttt{unet\_ch96} & 1.9M & 80.3±6.6 & 80.2±6.2 & 79.8±6.2 & 75.8±7.1 & 68.8±10.4 & 67.1±10.7 & 65.9±10.8 & 64.2±10.9 & 61.0±10.9 & 57.6±10.5 & 53.8±9.8 \\
\texttt{enc1L\_ch48\_unet} & 1.9M & 76.2±9.2 & 76.2±8.8 & 75.8±8.8 & 73.3±9.0 & 69.0±10.2 & 67.2±10.6 & 65.6±10.7 & 63.9±10.7 & 60.7±10.7 & 56.5±10.1 & 51.3±8.9 \\
\texttt{enc2L\_ch48\_unet} & 2.0M & 74.1±11.6 & 74.1±11.0 & 73.7±10.8 & 71.3±9.9 & 68.7±10.2 & 67.2±10.8 & 65.9±11.0 & 64.2±11.0 & 61.2±10.6 & 58.2±10.0 & 53.8±9.2 \\
\texttt{enc4L\_ch48\_unet} & 2.0M & 68.0±13.1 & 68.0±12.5 & 67.8±12.4 & 67.2±12.2 & 66.3±11.9 & 65.6±11.8 & 64.8±11.7 & 63.8±11.5 & 61.5±11.0 & 57.5±9.6 & 51.9±7.4 \\
\texttt{enc1L\_ch96\_unet} & 2.0M & 74.8±9.4 & 74.8±8.9 & 74.5±8.9 & 72.9±9.0 & 69.1±10.2 & 67.2±10.6 & 65.8±10.8 & 64.2±11.0 & 61.4±11.2 & 57.4±10.8 & 52.7±8.6 \\
\texttt{enc8L\_ch48\_unet} & 2.0M & 65.2±12.3 & 65.2±11.7 & 65.2±11.7 & 65.1±11.6 & 64.8±11.6 & 64.4±11.4 & 63.8±11.3 & 63.0±11.1 & 61.4±10.9 & 59.1±10.3 & 54.5±8.6 \\
\texttt{enc2L\_ch96\_unet} & 2.0M & 68.9±9.0 & 68.9±8.4 & 68.7±8.4 & 67.3±8.8 & 64.5±9.9 & 63.0±10.0 & 61.9±10.0 & 60.7±9.9 & 58.0±9.9 & 54.2±9.8 & 48.9±8.6 \\
\texttt{enc4L\_ch96\_unet} & 2.0M & 69.2±10.0 & 69.2±9.5 & 69.1±9.6 & 68.4±9.8 & 67.0±10.3 & 65.9±10.6 & 64.8±10.6 & 63.4±10.5 & 60.4±10.1 & 55.9±8.5 & 49.0±7.8 \\
\texttt{enc8L\_ch96\_unet} & 2.1M & 63.8±13.0 & 63.8±12.4 & 63.8±12.4 & 63.7±12.3 & 63.4±12.3 & 63.1±12.2 & 62.8±12.1 & 62.4±12.0 & 61.7±11.7 & 60.3±11.1 & \textbf{57.8±10.0} \\
\noalign{\vspace{-0.2em}}
\bottomrule
\end{tabular*}
\vspace{-0.9em}
\caption{\textbf{Denoising performance statistics of all architectural variants} after noise-isolation fine-tuning per noise level $\sigma$, aggregated across evaluation folds for the T1 detector channel reconstructions (extends \cref{tab:abl_psnr}).}
\vspace{-1.0em}
\label{tab:abl_psnr_ssim_all_T1}
\end{table*}

\begin{table*}[t]
\centering
\scriptsize
\setlength{\tabcolsep}{3.0pt}
\begin{tabular*}{1.0\textwidth}{@{\extracolsep{\fill}} l l c c c c c c c c c c c @{}}
\toprule
\noalign{\vspace{-0.2em}}
\textbf{Architecture} & \textbf{Params} & \textbf{$\mathbf{\sigma}$=\,0.0} & \textbf{0.002} & \textbf{0.021} & \textbf{0.059} & \textbf{0.117} & \textbf{0.193} & \textbf{0.288} & \textbf{0.402} & \textbf{0.609} & \textbf{0.951} & \textbf{2.0} \\
\noalign{\vspace{-0.2em}}
\midrule \noalign{\vspace{-0.2em}}

\multicolumn{13}{c}{\textbf{Denoised T2 Reconstructions PSNR Mean \& Std. Dev. [dB]}} \\[-0.2em]
\midrule
\texttt{enc1L\_ch8\_aspp} & 3.8k & 22.8±2.6 & 22.8±2.5 & 22.8±2.5 & 22.8±2.5 & 22.8±2.5 & 22.8±2.4 & 22.7±2.4 & 22.6±2.3 & 22.4±2.1 & 22.0±1.8 & 19.9±1.7 \\
\texttt{enc2L\_ch8\_aspp} & 4.0k & 23.7±4.2 & 23.7±4.0 & 23.7±4.0 & 23.6±4.0 & 23.6±3.9 & 23.5±3.8 & 23.3±3.5 & 23.0±3.2 & 22.6±2.7 & 22.0±2.0 & 19.6±1.1 \\
\texttt{enc4L\_ch8\_aspp} & 4.4k & 23.4±4.9 & 23.4±4.7 & 23.4±4.7 & 23.4±4.7 & 23.4±4.6 & 23.3±4.6 & 23.1±4.4 & 22.9±4.2 & 22.5±3.8 & 21.8±3.2 & 19.5±2.1 \\
\texttt{enc8L\_ch8\_aspp} & 5.4k & 19.9±1.9 & 19.9±1.8 & 19.9±1.8 & 19.9±1.8 & 19.9±1.8 & 19.9±1.8 & 19.9±1.8 & 19.9±1.8 & 20.0±1.8 & 20.0±1.9 & 19.1±2.1 \\
\texttt{enc1L\_ch16\_aspp} & 11.4k & 28.1±2.7 & 28.1±2.5 & 28.1±2.5 & 28.0±2.5 & 27.8±2.4 & 27.5±2.2 & 26.9±1.9 & 26.2±1.5 & 24.9±1.2 & 23.1±1.0 & 19.1±0.5 \\
\texttt{enc2L\_ch16\_aspp} & 12.0k & 28.8±3.1 & 28.8±2.9 & 28.8±2.9 & 28.7±2.9 & 28.6±2.8 & 28.2±2.5 & 27.6±2.1 & 26.9±1.7 & 25.5±1.3 & 23.6±1.3 & 19.6±0.6 \\
\texttt{enc4L\_ch16\_aspp} & 13.2k & 27.6±2.7 & 27.6±2.5 & 27.6±2.5 & 27.6±2.5 & 27.5±2.5 & 27.4±2.4 & 27.2±2.3 & 26.9±2.1 & 26.2±1.9 & 24.9±1.6 & \textbf{21.1±1.6} \\
\texttt{enc8L\_ch16\_aspp} & 15.6k & 24.0±5.5 & 24.0±5.2 & 24.0±5.2 & 23.9±5.2 & 23.9±5.2 & 23.9±5.1 & 23.8±5.0 & 23.6±4.8 & 23.1±4.4 & 22.3±3.7 & 19.8±2.5 \\
\texttt{enc1L\_ch48\_aspp} & 85.1k & 27.7±2.2 & 27.7±2.1 & 27.7±2.1 & 27.6±2.1 & 27.4±2.1 & 27.2±2.1 & 26.8±2.0 & 26.3±1.8 & 25.2±1.5 & 23.2±1.1 & 18.6±1.1 \\
\texttt{enc2L\_ch48\_aspp} & 88.8k & \textbf{30.1±3.2} & \textbf{30.1±3.1} & \textbf{30.1±3.0} & \textbf{29.9±2.8} & 29.3±2.5 & 28.6±2.0 & 27.7±1.6 & 26.7±1.4 & 25.0±1.3 & 22.8±1.4 & 18.7±0.8 \\
\texttt{enc4L\_ch48\_aspp} & 96.7k & 28.6±2.6 & 28.6±2.4 & 28.6±2.4 & 28.5±2.4 & 28.5±2.4 & 28.3±2.3 & 28.0±2.2 & 27.6±2.0 & 26.7±1.6 & 25.1±1.3 & 20.9±1.2 \\
\texttt{enc8L\_ch48\_aspp} & 111.3k & 27.9±2.7 & 27.9±2.5 & 27.9±2.5 & 27.9±2.5 & 27.8±2.5 & 27.7±2.4 & 27.5±2.3 & 27.2±2.2 & 26.5±1.9 & 25.0±1.5 & 21.0±1.2 \\
\texttt{enc1L\_ch96\_aspp} & 326.2k & 28.3±2.3 & 28.3±2.2 & 28.3±2.2 & 28.2±2.2 & 27.9±2.1 & 27.6±2.1 & 27.2±1.9 & 26.3±1.5 & 24.1±1.2 & 21.1±1.8 & 16.5±1.8 \\
\texttt{enc2L\_ch96\_aspp} & 337.9k & 29.9±3.0 & 29.9±2.9 & 29.9±2.9 & 29.8±2.8 & 29.5±2.7 & \textbf{29.2±2.5} & 28.7±2.3 & 27.9±2.1 & 26.3±2.0 & 23.9±1.8 & 19.2±1.9 \\
\texttt{enc4L\_ch96\_aspp} & 365.2k & 29.9±3.1 & 29.9±3.0 & 29.9±3.0 & 29.8±2.9 & \textbf{29.6±2.8} & 29.2±2.6 & \textbf{28.8±2.3} & \textbf{28.2±2.1} & \textbf{27.1±1.9} & \textbf{25.2±1.6} & 20.5±1.2 \\
\texttt{enc8L\_ch96\_aspp} & 415.4k & 29.3±2.9 & 29.3±2.8 & 29.3±2.8 & 29.2±2.7 & 29.1±2.7 & 28.8±2.6 & 28.3±2.3 & 27.7±2.0 & 26.4±1.6 & 24.6±1.4 & 20.3±0.8 \\
\texttt{unet\_ch8} & 1.9M & 24.3±3.1 & 24.3±3.0 & 24.3±3.0 & 24.3±2.9 & 24.3±2.9 & 24.2±2.8 & 23.8±2.6 & 23.2±2.2 & 22.7±2.0 & 21.4±2.2 & 17.1±1.6 \\
\texttt{unet\_ch16} & 1.9M & 23.3±2.7 & 23.3±2.6 & 23.3±2.6 & 23.2±2.5 & 23.2±2.6 & 23.0±2.3 & 23.0±2.4 & 22.2±1.9 & 21.0±1.2 & 20.2±0.7 & 19.7±1.3 \\
\texttt{enc1L\_ch8\_unet} & 1.9M & 23.7±3.0 & 23.7±2.8 & 23.7±2.8 & 23.7±2.9 & 23.6±2.9 & 23.6±3.0 & 23.4±2.9 & 23.2±2.8 & 22.6±2.7 & 21.4±2.0 & 19.1±1.5 \\
\texttt{enc2L\_ch8\_unet} & 1.9M & 23.7±2.8 & 23.7±2.6 & 23.7±2.6 & 23.7±2.6 & 23.6±2.6 & 23.4±2.6 & 23.3±2.5 & 23.1±2.5 & 22.7±2.4 & 22.1±2.4 & 19.8±1.9 \\
\texttt{enc4L\_ch8\_unet} & 1.9M & 21.2±3.1 & 21.2±3.0 & 21.2±3.0 & 21.2±3.0 & 21.2±3.0 & 21.2±3.0 & 21.2±3.0 & 21.1±3.0 & 21.1±3.0 & 21.0±3.0 & 19.1±2.7 \\
\texttt{enc8L\_ch8\_unet} & 1.9M & 21.2±2.7 & 21.2±2.6 & 21.2±2.6 & 21.2±2.6 & 21.1±2.6 & 21.1±2.5 & 21.1±2.5 & 21.1±2.6 & 21.1±2.6 & 20.9±2.6 & 19.2±2.1 \\
\texttt{enc1L\_ch16\_unet} & 1.9M & 23.7±3.4 & 23.7±3.2 & 23.7±3.2 & 23.8±3.3 & 23.7±3.2 & 23.4±3.0 & 23.1±2.9 & 23.1±3.0 & 22.2±2.5 & 20.7±1.4 & 18.1±0.8 \\
\texttt{unet\_ch48} & 1.9M & 24.3±3.3 & 24.3±3.1 & 24.3±3.1 & 24.4±3.2 & 24.3±3.2 & 24.0±3.0 & 23.9±3.0 & 23.2±2.8 & 21.6±2.0 & 20.4±1.1 & 18.6±1.4 \\
\texttt{enc2L\_ch16\_unet} & 1.9M & 24.0±3.5 & 24.0±3.3 & 24.0±3.3 & 24.0±3.3 & 23.9±3.4 & 23.8±3.2 & 23.6±3.1 & 23.3±2.9 & 22.9±2.7 & 22.0±2.1 & 19.2±0.9 \\
\texttt{enc4L\_ch16\_unet} & 1.9M & 23.0±3.0 & 23.0±2.9 & 23.0±2.9 & 23.0±2.9 & 23.0±2.8 & 22.9±2.8 & 22.7±2.7 & 22.6±2.7 & 22.3±2.5 & 21.6±2.1 & 19.2±1.4 \\
\texttt{enc8L\_ch16\_unet} & 1.9M & 20.5±2.1 & 20.5±2.0 & 20.5±2.0 & 20.5±2.0 & 20.5±2.0 & 20.5±2.0 & 20.5±2.0 & 20.5±2.0 & 20.5±2.1 & 20.3±2.0 & 19.0±2.0 \\
\texttt{unet\_ch96} & 1.9M & 23.0±2.2 & 23.0±2.1 & 23.0±2.1 & 23.0±2.1 & 23.0±2.1 & 22.9±2.0 & 22.8±1.9 & 22.8±2.2 & 22.4±2.3 & 21.6±2.0 & 20.9±2.4 \\
\texttt{enc1L\_ch48\_unet} & 1.9M & 23.9±2.5 & 23.9±2.3 & 23.9±2.3 & 23.8±2.3 & 23.7±2.3 & 23.7±2.3 & 23.4±2.2 & 22.9±1.9 & 21.9±1.4 & 21.1±1.3 & 20.1±1.8 \\
\texttt{enc2L\_ch48\_unet} & 2.0M & 22.6±2.3 & 22.6±2.1 & 22.6±2.1 & 22.6±2.2 & 22.5±2.1 & 22.4±2.1 & 22.2±2.1 & 22.0±2.1 & 21.5±2.1 & 21.1±2.1 & 19.6±2.0 \\
\texttt{enc4L\_ch48\_unet} & 2.0M & 22.4±2.5 & 22.4±2.3 & 22.4±2.3 & 22.4±2.3 & 22.4±2.3 & 22.3±2.3 & 22.2±2.3 & 22.1±2.4 & 21.8±2.3 & 21.3±2.2 & 19.9±2.6 \\
\texttt{enc1L\_ch96\_unet} & 2.0M & 23.5±2.6 & 23.5±2.5 & 23.5±2.5 & 23.5±2.5 & 23.4±2.5 & 23.3±2.5 & 22.9±2.2 & 22.5±2.2 & 21.8±2.8 & 20.8±2.9 & 19.4±1.8 \\
\texttt{enc8L\_ch48\_unet} & 2.0M & 21.1±1.9 & 21.1±1.8 & 21.1±1.8 & 21.1±1.8 & 21.1±1.8 & 21.1±1.8 & 21.1±1.8 & 21.1±1.9 & 21.0±1.8 & 20.8±1.8 & 19.3±1.8 \\
\texttt{enc2L\_ch96\_unet} & 2.0M & 25.0±3.3 & 25.0±3.1 & 25.0±3.1 & 25.0±3.1 & 24.8±3.1 & 24.9±3.2 & 24.6±3.1 & 24.5±3.1 & 23.1±2.3 & 21.8±2.1 & 20.4±2.2 \\
\texttt{enc4L\_ch96\_unet} & 2.0M & 23.3±3.6 & 23.3±3.4 & 23.3±3.4 & 23.3±3.4 & 23.3±3.5 & 23.3±3.4 & 23.1±3.3 & 22.9±3.2 & 22.0±2.3 & 20.6±1.5 & 18.3±1.1 \\
\texttt{enc8L\_ch96\_unet} & 2.1M & 20.5±2.4 & 20.5±2.3 & 20.5±2.3 & 20.5±2.3 & 20.5±2.3 & 20.5±2.3 & 20.5±2.3 & 20.5±2.3 & 20.5±2.4 & 20.4±2.4 & 19.3±2.4 \\

\midrule \noalign{\vspace{-0.2em}}

\multicolumn{13}{c}{\textbf{Denoised T2 Reconstructions SSIM Mean \& Std. Dev. [\%]}} \\[-0.2em]
\midrule
\texttt{enc1L\_ch8\_aspp} & 3.8k & 67.2±13.6 & 67.2±12.9 & 67.2±12.9 & 67.1±12.9 & 66.9±12.8 & 66.4±12.5 & 65.6±12.2 & 64.3±11.9 & 62.2±12.1 & 59.2±13.3 & 52.9±16.2 \\
\texttt{enc2L\_ch8\_aspp} & 4.0k & 70.8±16.8 & 70.8±16.0 & 70.7±16.0 & 70.4±15.9 & 69.5±15.6 & 67.6±15.0 & 64.3±14.1 & 60.2±13.3 & 53.6±12.5 & 45.8±11.5 & 32.9±10.1 \\
\texttt{enc4L\_ch8\_aspp} & 4.4k & 65.8±18.7 & 65.8±17.8 & 65.7±17.8 & 65.6±17.7 & 65.0±17.5 & 63.8±16.9 & 61.7±16.0 & 58.8±15.1 & 53.4±13.7 & 46.5±12.1 & 35.3±8.1 \\
\texttt{enc8L\_ch8\_aspp} & 5.4k & 60.9±17.3 & 60.9±16.5 & 60.9±16.5 & 60.8±16.4 & 60.5±16.3 & 59.8±16.0 & 58.5±15.6 & 56.7±15.1 & 53.3±14.4 & 48.8±13.6 & 40.5±10.7 \\
\texttt{enc1L\_ch16\_aspp} & 11.4k & 80.6±14.4 & 80.6±13.7 & 80.4±13.7 & 79.7±13.4 & 77.8±12.8 & 74.1±12.0 & 68.6±11.4 & 62.0±11.5 & 51.8±12.3 & 40.8±12.1 & 25.3±8.0 \\
\texttt{enc2L\_ch16\_aspp} & 12.0k & 79.6±13.2 & 79.6±12.6 & 79.6±12.6 & 79.2±12.4 & 78.0±12.2 & 75.4±11.7 & 71.2±11.6 & 65.5±12.2 & 56.2±14.1 & 45.5±14.7 & 29.5±10.1 \\
\texttt{enc4L\_ch16\_aspp} & 13.2k & 74.5±14.0 & 74.5±13.4 & 74.5±13.4 & 74.4±13.3 & 74.0±13.2 & 73.1±13.0 & 71.6±12.6 & 69.3±12.2 & 64.6±11.5 & 57.7±10.4 & 44.6±7.5 \\
\texttt{enc8L\_ch16\_aspp} & 15.6k & 65.0±19.1 & 65.0±18.2 & 65.0±18.2 & 65.0±18.2 & 64.8±18.1 & 64.3±17.9 & 63.5±17.6 & 62.1±17.2 & 59.2±16.4 & 54.6±15.1 & 45.4±11.4 \\
\texttt{enc1L\_ch48\_aspp} & 85.1k & 77.3±12.2 & 77.3±11.6 & 77.2±11.6 & 76.7±11.8 & 75.5±12.2 & 73.9±12.4 & 71.8±12.5 & 69.1±12.4 & 64.2±12.3 & 56.5±12.7 & 41.1±11.0 \\
\texttt{enc2L\_ch48\_aspp} & 88.8k & \textbf{85.3±8.8} & \textbf{85.3±8.4} & \textbf{85.1±8.3} & \textbf{83.7±8.1} & \textbf{80.2±7.9} & 75.4±8.5 & 69.5±9.7 & 62.5±11.2 & 52.3±12.5 & 41.2±12.3 & 26.1±8.3 \\
\texttt{enc4L\_ch48\_aspp} & 96.7k & 76.5±13.3 & 76.5±12.7 & 76.5±12.7 & 76.4±12.6 & 76.0±12.5 & 75.2±12.2 & 73.8±11.8 & 71.6±11.3 & 67.1±10.8 & 60.2±10.4 & 46.6±7.4 \\
\texttt{enc8L\_ch48\_aspp} & 111.3k & 73.3±15.1 & 73.3±14.4 & 73.3±14.4 & 73.2±14.3 & 72.8±14.2 & 72.1±13.9 & 70.9±13.5 & 69.2±13.0 & 65.6±12.6 & 60.1±12.4 & 49.1±10.2 \\
\texttt{enc1L\_ch96\_aspp} & 326.2k & 78.4±11.5 & 78.4±11.0 & 78.4±11.0 & 77.8±11.1 & 76.3±11.3 & 74.2±11.4 & 71.9±11.3 & 68.4±11.1 & 61.0±11.8 & 50.6±13.3 & 33.8±11.0 \\
\texttt{enc2L\_ch96\_aspp} & 337.9k & 81.0±11.8 & 81.0±11.2 & 80.9±11.2 & 80.4±11.3 & 78.9±11.6 & \textbf{77.2±11.7} & \textbf{74.7±11.6} & 71.4±11.2 & 65.1±10.4 & 56.5±8.9 & 41.8±5.6 \\
\texttt{enc4L\_ch96\_aspp} & 365.2k & 79.6±12.5 & 79.6±11.9 & 79.5±11.9 & 79.1±11.8 & 78.1±11.8 & 76.6±11.8 & 74.6±11.6 & 72.1±11.4 & 67.4±11.2 & 60.6±10.6 & 46.6±7.8 \\
\texttt{enc8L\_ch96\_aspp} & 415.4k & 77.4±14.4 & 77.4±13.7 & 77.3±13.7 & 77.1±13.6 & 76.3±13.5 & 74.9±13.2 & 72.5±12.8 & 68.9±12.6 & 61.5±13.0 & 51.7±12.8 & 37.1±10.5 \\
\texttt{unet\_ch8} & 1.9M & 77.1±14.3 & 77.1±13.6 & 77.0±13.6 & 76.7±13.7 & 75.3±13.8 & 73.9±14.1 & 72.4±14.1 & 70.0±13.8 & 65.1±13.0 & 60.1±12.0 & 50.9±12.2 \\
\texttt{unet\_ch16} & 1.9M & 71.6±13.1 & 71.6±12.5 & 71.6±12.5 & 71.4±12.6 & 70.3±13.0 & 69.4±13.3 & 68.7±13.6 & 67.6±13.7 & 65.0±13.3 & 62.0±13.1 & 57.2±13.1 \\
\texttt{enc1L\_ch8\_unet} & 1.9M & 74.4±13.9 & 74.4±13.2 & 74.4±13.2 & 74.1±13.3 & 73.1±13.7 & 71.9±13.9 & 70.6±14.0 & 68.7±14.1 & 64.4±13.5 & 58.0±13.5 & 50.0±13.6 \\
\texttt{enc2L\_ch8\_unet} & 1.9M & 76.6±6.4 & 76.6±6.0 & 76.6±6.0 & 76.4±6.0 & 75.7±6.1 & 74.7±6.4 & 73.6±6.8 & \textbf{72.6±7.0} & \textbf{70.7±7.2} & \textbf{67.7±7.1} & \textbf{61.3±6.6} \\
\texttt{enc4L\_ch8\_unet} & 1.9M & 64.1±18.4 & 64.1±17.5 & 64.1±17.5 & 64.0±17.5 & 63.8±17.5 & 63.6±17.5 & 63.1±17.4 & 62.6±17.2 & 61.3±16.8 & 59.2±16.1 & 53.8±13.6 \\
\texttt{enc8L\_ch8\_unet} & 1.9M & 62.0±17.2 & 62.0±16.4 & 62.0±16.4 & 61.9±16.3 & 61.8±16.3 & 61.7±16.4 & 61.6±16.4 & 61.4±16.4 & 61.0±16.3 & 60.1±16.1 & 57.2±14.8 \\
\texttt{enc1L\_ch16\_unet} & 1.9M & 74.3±13.3 & 74.3±12.6 & 74.2±12.6 & 73.9±12.8 & 72.7±13.3 & 71.6±13.6 & 70.4±13.6 & 68.9±13.4 & 65.5±12.5 & 59.8±12.2 & 50.5±12.1 \\
\texttt{unet\_ch48} & 1.9M & 73.5±15.2 & 73.5±14.4 & 73.4±14.4 & 73.2±14.5 & 72.3±15.0 & 71.1±15.3 & 69.9±15.2 & 67.9±14.9 & 63.7±14.0 & 59.1±13.8 & 51.4±14.4 \\
\texttt{enc2L\_ch16\_unet} & 1.9M & 74.3±12.6 & 74.3±12.0 & 74.3±12.0 & 74.0±12.0 & 73.2±12.1 & 72.1±12.3 & 71.0±12.3 & 69.6±12.2 & 66.0±11.8 & 60.4±11.9 & 51.1±13.0 \\
\texttt{enc4L\_ch16\_unet} & 1.9M & 69.0±16.5 & 69.0±15.7 & 69.0±15.7 & 68.8±15.6 & 68.5±15.6 & 68.0±15.6 & 67.3±15.5 & 66.5±15.4 & 64.9±15.2 & 62.6±14.7 & 57.4±13.5 \\
\texttt{enc8L\_ch16\_unet} & 1.9M & 60.5±16.3 & 60.5±15.5 & 60.5±15.5 & 60.4±15.5 & 60.3±15.5 & 60.2±15.6 & 60.0±15.6 & 59.8±15.6 & 59.2±15.5 & 58.1±15.1 & 55.2±13.6 \\
\texttt{unet\_ch96} & 1.9M & 72.5±12.4 & 72.5±11.8 & 72.4±11.8 & 72.2±12.0 & 71.2±12.7 & 70.3±13.0 & 69.6±13.0 & 68.6±13.2 & 66.3±13.5 & 62.7±13.6 & 56.1±12.6 \\
\texttt{enc1L\_ch48\_unet} & 1.9M & 74.4±13.8 & 74.4±13.1 & 74.4±13.1 & 74.1±13.2 & 73.2±13.8 & 72.0±14.2 & 70.9±14.3 & 69.5±14.4 & 66.5±14.5 & 62.4±14.2 & 55.6±13.6 \\
\texttt{enc2L\_ch48\_unet} & 2.0M & 71.5±13.2 & 71.5±12.6 & 71.5±12.6 & 71.2±12.8 & 70.1±13.3 & 68.9±14.0 & 68.0±14.5 & 66.9±14.7 & 64.4±14.4 & 62.0±13.9 & 57.0±13.9 \\
\texttt{enc4L\_ch48\_unet} & 2.0M & 70.1±15.7 & 70.1±14.9 & 70.0±14.9 & 69.8±14.9 & 69.4±14.9 & 68.6±15.0 & 67.7±15.1 & 66.8±15.1 & 65.2±15.1 & 62.5±14.6 & 57.2±14.0 \\
\texttt{enc1L\_ch96\_unet} & 2.0M & 72.4±13.4 & 72.4±12.8 & 72.4±12.8 & 72.2±12.9 & 71.4±13.3 & 70.5±13.5 & 69.4±13.6 & 68.1±13.5 & 65.5±13.6 & 62.2±13.8 & 56.9±13.6 \\
\texttt{enc8L\_ch48\_unet} & 2.0M & 62.4±16.6 & 62.4±15.8 & 62.4±15.8 & 62.4±15.8 & 62.4±15.8 & 62.2±15.8 & 62.0±15.8 & 61.7±15.8 & 61.2±15.8 & 60.3±15.5 & 57.1±14.2 \\
\texttt{enc2L\_ch96\_unet} & 2.0M & 73.8±16.3 & 73.8±15.2 & 73.8±15.2 & 73.5±15.3 & 72.6±15.6 & 71.4±15.8 & 70.0±15.4 & 67.7±14.3 & 62.4±12.2 & 54.8±10.9 & 43.4±10.9 \\
\texttt{enc4L\_ch96\_unet} & 2.0M & 71.6±14.7 & 71.6±14.0 & 71.6±14.0 & 71.3±14.1 & 70.6±14.3 & 69.7±14.4 & 68.8±14.4 & 67.7±14.2 & 64.7±13.6 & 60.2±12.8 & 51.9±11.1 \\
\texttt{enc8L\_ch96\_unet} & 2.1M & 60.3±18.0 & 60.3±17.1 & 60.2±17.1 & 60.2±17.1 & 60.1±17.1 & 60.0±17.2 & 59.8±17.2 & 59.7±17.1 & 59.3±16.9 & 58.6±16.5 & 56.3±15.0 \\
\noalign{\vspace{-0.2em}}
\bottomrule
\end{tabular*}
\vspace{-0.9em}
\caption{\textbf{Denoising performance statistics of all architectural variants} after noise-isolation fine-tuning per noise level $\sigma$, aggregated across evaluation folds for the T2 detector channel reconstructions (extends \cref{tab:abl_psnr}).}
\vspace{-1.0em}
\label{tab:abl_psnr_ssim_all_T2}
\end{table*}
\endgroup

\begingroup
\renewcommand{\thefigure}{B\arabic{figure}}%
\setcounter{figure}{0}%
\begin{landscape}
\begin{figure}[p]
    \makebox[\linewidth][c]{\includegraphics[width=1.05\linewidth]{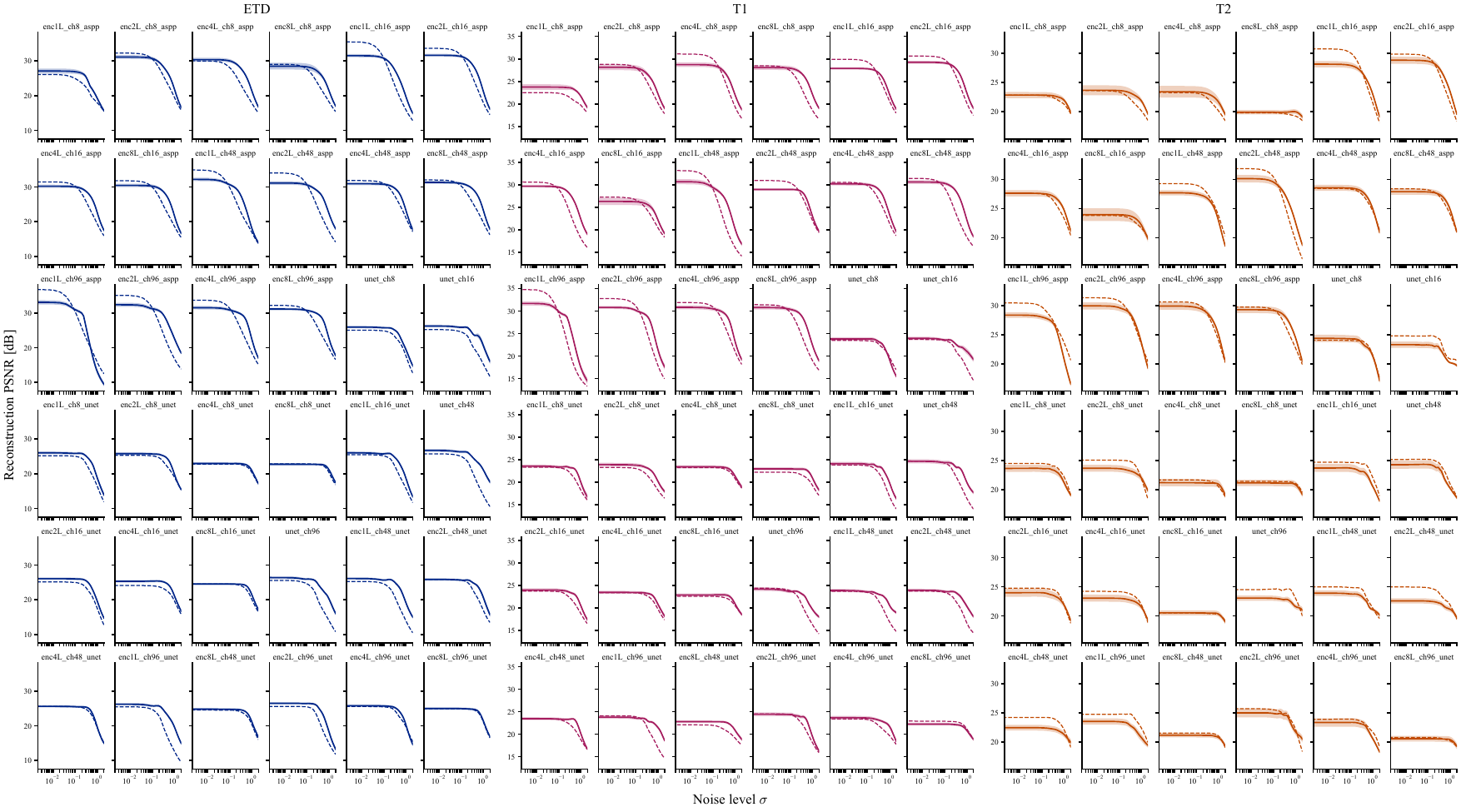}}
    \captionsetup{justification=centering}
    \caption{\textbf{Effect of noise-isolation fine-tuning on denoising performance across architectures and detector channels.}\\Denoised reconstruction \textbf{PSNR} for pre-trained models (\rule[0.5ex]{0.45em}{1pt}\hspace{0.2em}\rule[0.5ex]{0.45em}{1pt}\ dashed lines) versus fine-tuned models (\rlap{\textcolor{black!25}{\rule[0.1ex]{1.2em}{1ex}}}\textcolor{black}{\rule[0.5ex]{1.2em}{1pt}}\ solid lines with 99\% confidence intervals).}
    \label{fig:psnr_vs_sigma_all}
\end{figure}
\end{landscape}

\begin{landscape}
\begin{figure}[p]
    \makebox[\linewidth][c]{\includegraphics[width=1.05\linewidth]{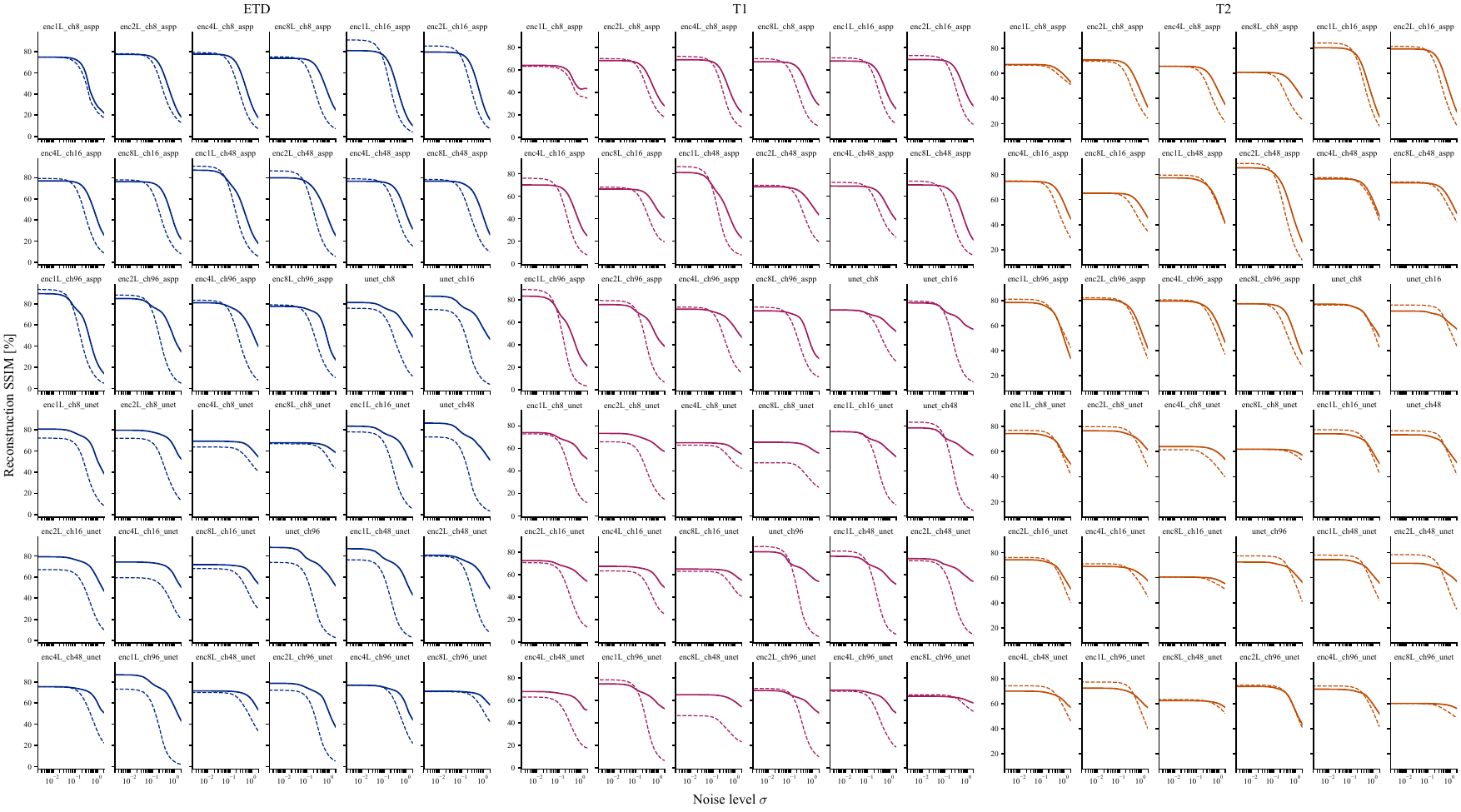}}
    \captionsetup{justification=centering}
    \caption{\textbf{Effect of noise-isolation fine-tuning on denoising performance across architectures and detector channels.}\\Denoised reconstruction \textbf{SSIM} for pre-trained models (\rule[0.5ex]{0.45em}{1pt}\hspace{0.2em}\rule[0.5ex]{0.45em}{1pt}\ dashed lines) versus fine-tuned models (\rlap{\textcolor{black!25}{\rule[0.1ex]{1.2em}{1ex}}}\textcolor{black}{\rule[0.5ex]{1.2em}{1pt}}\ solid lines with 99\% confidence intervals).}
    \label{fig:ssim_vs_sigma_all}
\end{figure}
\end{landscape}

\begin{figure*}[p]
    \vspace*{-1.0cm}
    \makebox[\linewidth][c]
    {\includegraphics[width=0.93\linewidth]{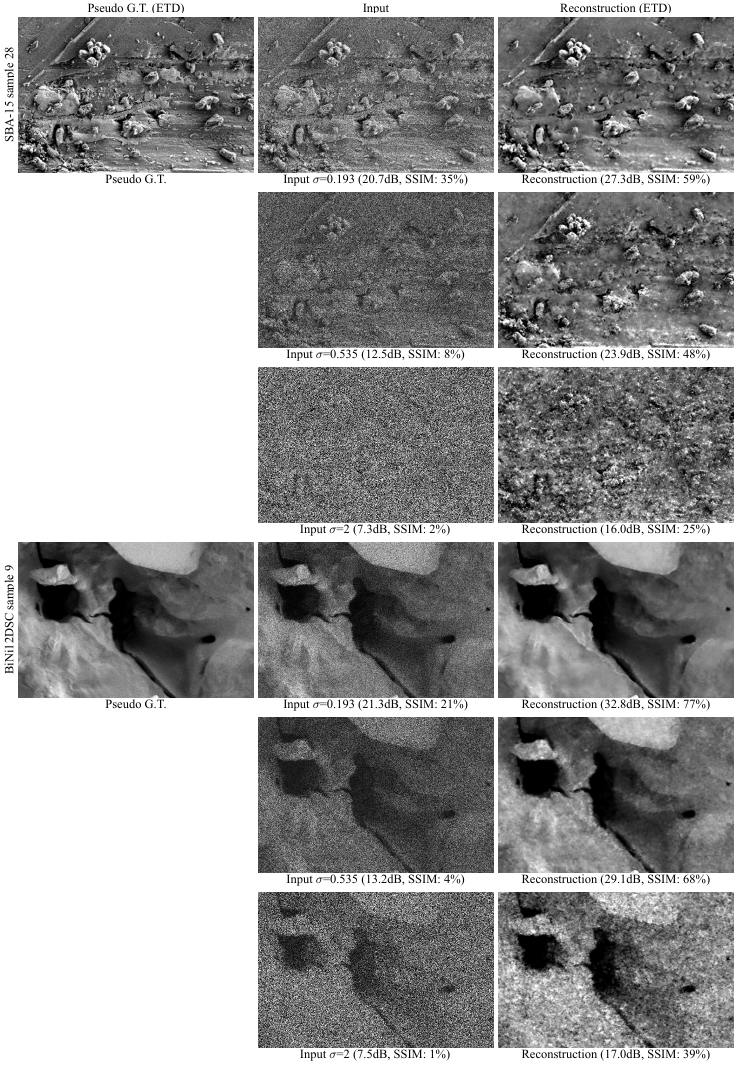}}
    \vspace{-2.0em}
    \captionsetup{justification=centering}
    \caption{\textbf{Denoising performance} per noise level of the \texttt{en4L\_ch96\_aspp} architecture after noise-isolation fine-tuning ($5\times$ zoom).}
    \label{fig:denoising_progression}
\end{figure*}
\endgroup

\begingroup
\renewcommand{\thefigure}{D\arabic{figure}}%
\setcounter{figure}{0}%
\begin{figure*}[p]
    \vspace*{-1.0cm}
    \makebox[\linewidth][c]
    {\includegraphics[width=1.01\linewidth]{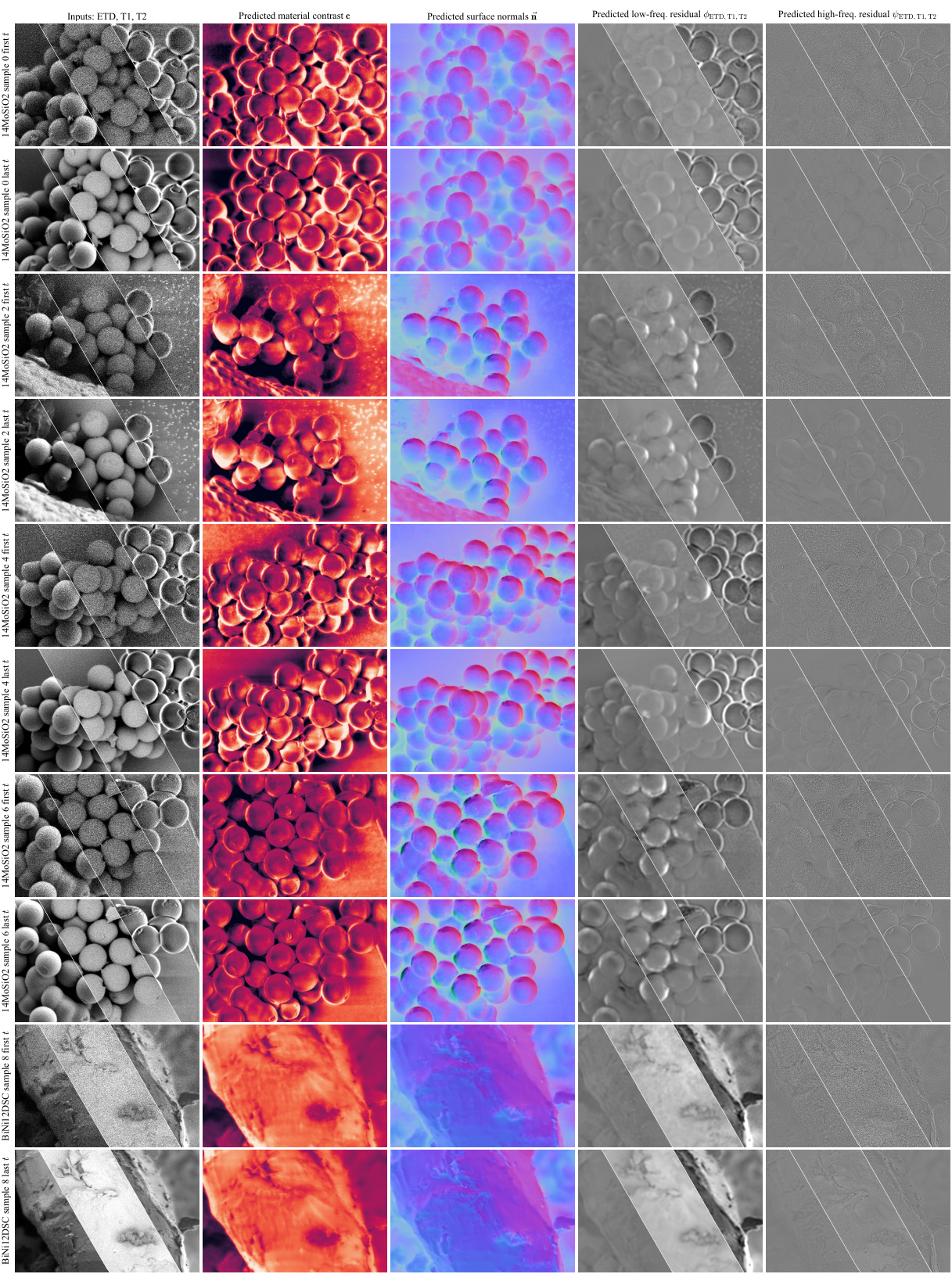}}
    \vspace{-2.0em}
    \captionsetup{justification=centering}
    \caption{\textbf{Examples of intrinsic image components} predicted by the \texttt{en4L\_ch96\_aspp} architecture after noise-isolation fine-tuning.}
    \label{fig:iics_1}
\end{figure*}
\begin{figure*}[p]
    \vspace*{-1.0cm}
    \makebox[\linewidth][c]
    {\includegraphics[width=1.01\linewidth]{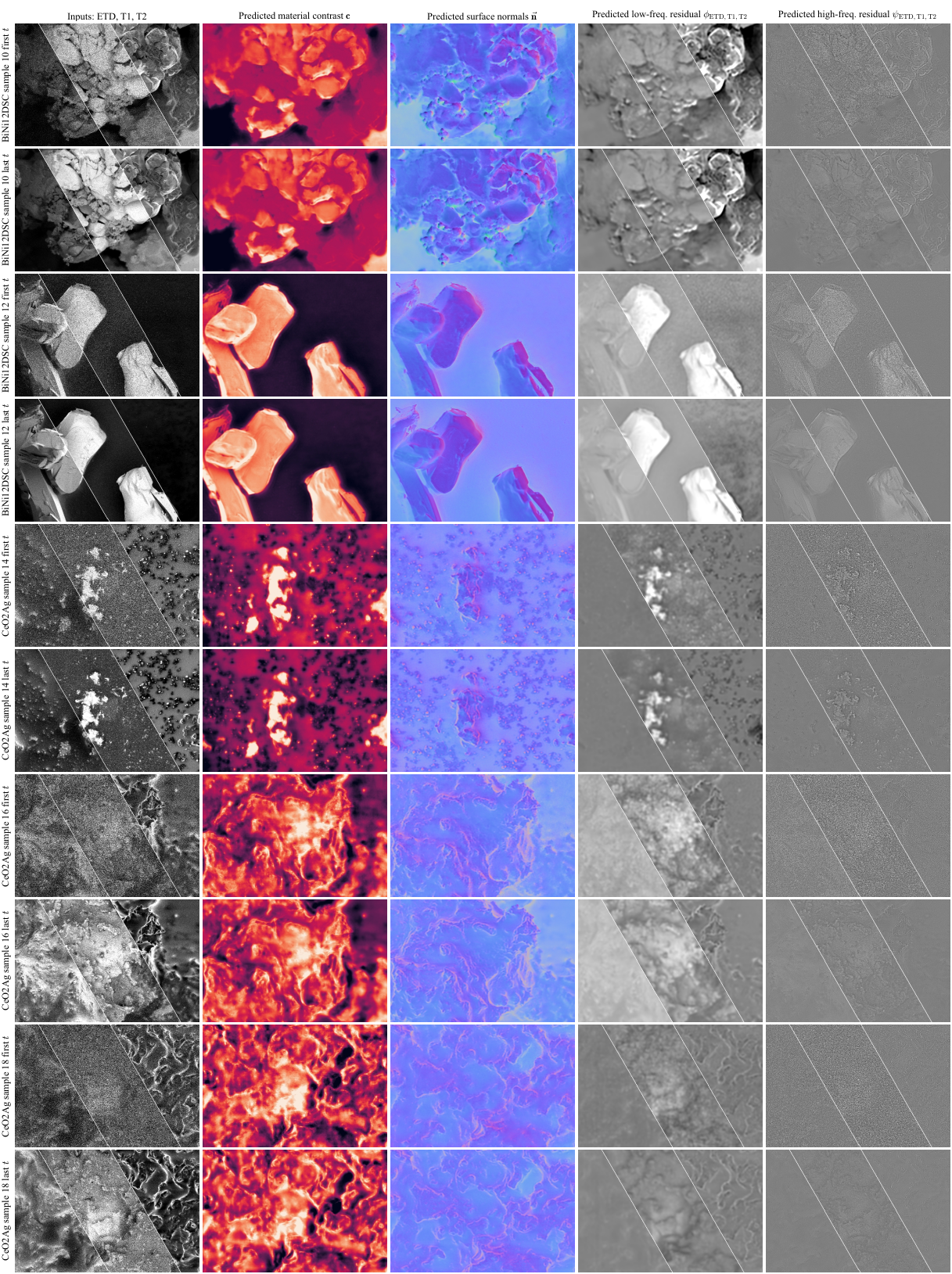}}
    \vspace{-2.0em}
    \captionsetup{justification=centering}
    \caption{\textbf{Examples of intrinsic image components} predicted by the \texttt{en4L\_ch96\_aspp} architecture after noise-isolation fine-tuning.}
    \label{fig:iics_2}
\end{figure*}
\begin{figure*}[p]
    \vspace*{-1.0cm}
    \makebox[\linewidth][c]
    {\includegraphics[width=1.01\linewidth]{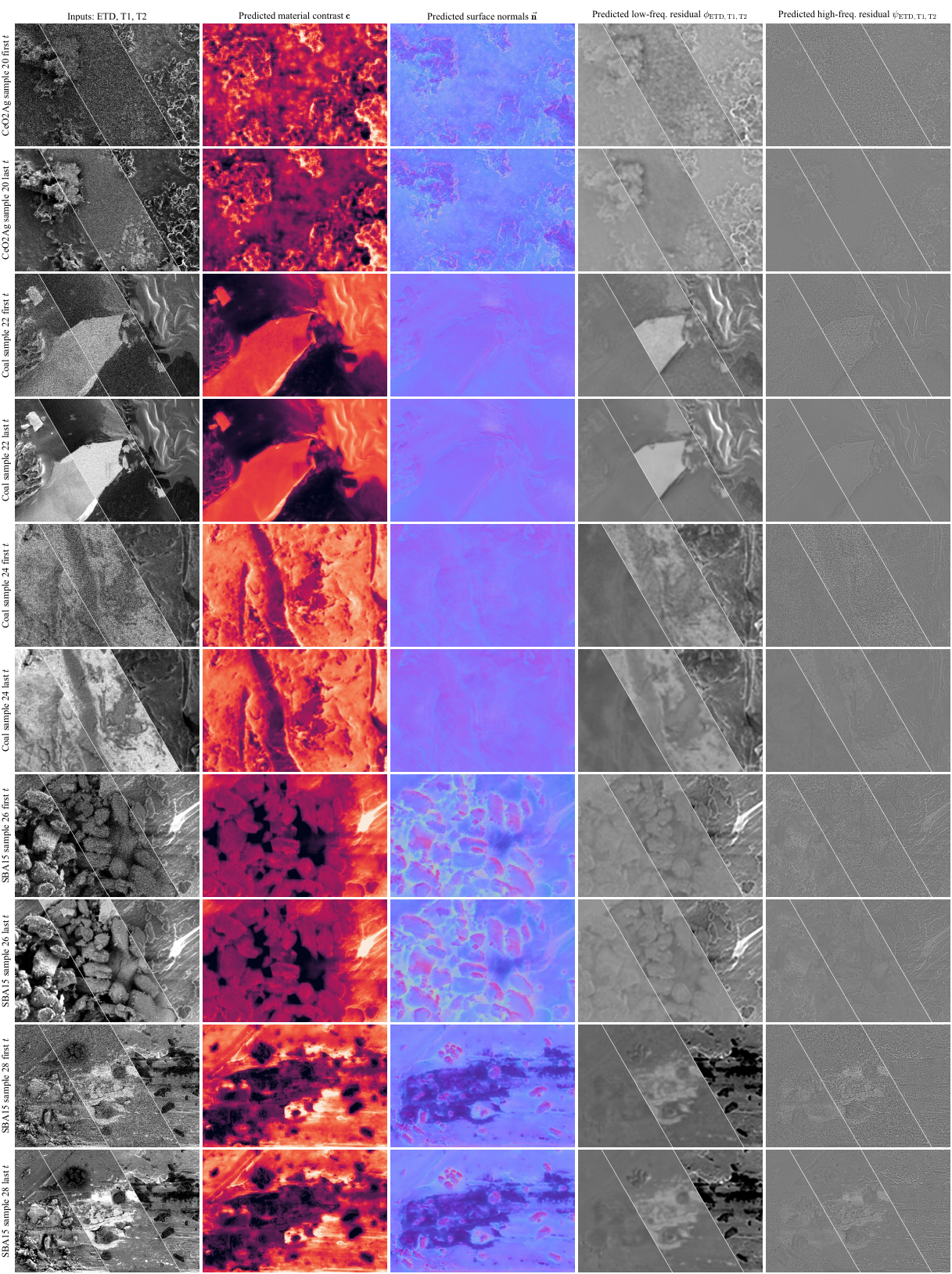}}
    \vspace{-2.0em}
    \captionsetup{justification=centering}
    \caption{\textbf{Examples of intrinsic image components} predicted by the \texttt{en4L\_ch96\_aspp} architecture after noise-isolation fine-tuning.}
    \label{fig:iics_3}
\end{figure*}
\begin{figure*}[p]
    \vspace*{-1.0cm}
    \makebox[\linewidth][c]
    {\includegraphics[width=1.01\linewidth]{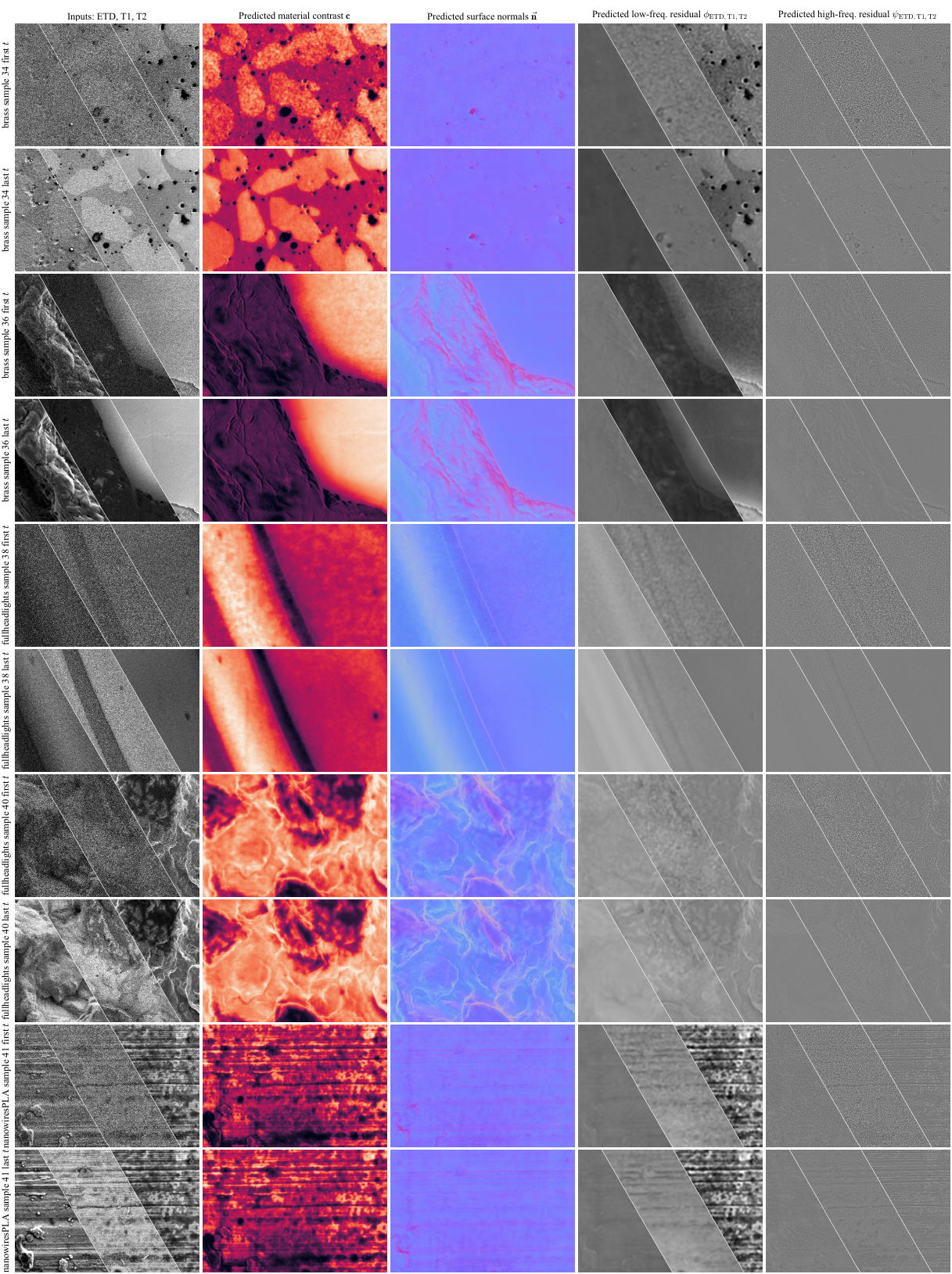}}
    \vspace{-2.0em}
    \captionsetup{justification=centering}
    \caption{\textbf{Examples of intrinsic image components} predicted by the \texttt{en4L\_ch96\_aspp} architecture after noise-isolation fine-tuning.}
    \label{fig:iics_4}
\end{figure*}
\endgroup

\begingroup
\renewcommand{\thetable}{E\arabic{table}}%
\setcounter{table}{0}%
\begin{table*}[t]
\centering
\setlength{\tabcolsep}{3.0pt}
\begin{tabular*}{1.0\textwidth}{@{\extracolsep{\fill}} l @{\hspace{0pt}} r r r r r @{}}
\toprule
\textbf{Architecture} & \textbf{Params} & \textbf{Peak Act.\ Memory [GiB]} & \textbf{GFLOPs} & \textbf{Latency [ms, median]} & \textbf{Latency [ms, p95]} \\

\midrule
\multicolumn{6}{c}{Encoder\,+\,ASPP Family} \\
\midrule
\texttt{enc1L\_ch8\_aspp} & 3.8k & 0.555 & \textbf{11.3} & 599 & 985 \\
\texttt{enc2L\_ch8\_aspp} & 4.0k & 0.555 & 11.9 & \textbf{557} & \textbf{593} \\
\texttt{enc4L\_ch8\_aspp} & 4.4k & 0.555 & 13.3 & 620 & 632 \\
\texttt{enc8L\_ch8\_aspp} & 5.4k & 0.555 & 16.1 & 720 & 768 \\
\texttt{enc1L\_ch16\_aspp} & 11.4k & 0.696 & 34.4 & 733 & 808 \\
\texttt{enc2L\_ch16\_aspp} & 12.0k & 0.602 & 36.3 & 800 & 865 \\
\texttt{enc4L\_ch16\_aspp} & 13.2k & 0.696 & 40.3 & 961 & 1124 \\
\texttt{enc8L\_ch16\_aspp} & 15.6k & 0.696 & 47.5 & 1069 & 1160 \\
\texttt{enc1L\_ch48\_aspp} & 85.1k & 1.403 & 259.3 & 1652 & 2645 \\
\texttt{enc2L\_ch48\_aspp} & 88.8k & 1.403 & 271.0 & 1652 & 1929 \\
\texttt{enc4L\_ch48\_aspp} & 96.7k & 1.403 & 295.5 & 1888 & 2264 \\
\texttt{enc8L\_ch48\_aspp} & 111.3k & 1.403 & 341.3 & 2361 & 2680 \\
\texttt{enc1L\_ch96\_aspp} & 326.2k & 2.806 & 994.3 & 6227 & 8767 \\
\texttt{enc2L\_ch96\_aspp} & 337.9k & 2.806 & 1030.9 & 6638 & 7619 \\
\texttt{enc4L\_ch96\_aspp} & 365.2k & 2.806 & 1116.5 & 6476 & 7916 \\
\texttt{enc8L\_ch96\_aspp} & 415.4k & 2.806 & 1273.7 & 8091 & 10059 \\

\midrule
\multicolumn{6}{c}{Pure UNet Family} \\
\midrule
\texttt{unet\_ch8} & 1.9M & 0.415 & 425.8 & 4526 & 6453 \\
\texttt{unet\_ch16} & 1.9M & 0.415 & 429.1 & 3282 & 4803 \\
\texttt{unet\_ch48} & 1.9M & 0.415 & 442.4 & 2363 & 4345 \\
\texttt{unet\_ch96} & 1.9M & 0.561 & 462.3 & 4116 & 6985 \\

\midrule
\multicolumn{6}{c}{Encoder\,+\,UNet Family} \\
\midrule
\texttt{enc1L\_ch8\_unet} & 1.9M & 0.415 & 431.0 & 2158 & 2923 \\
\texttt{enc2L\_ch8\_unet} & 1.9M & 0.415 & 431.6 & 2121 & 2569 \\
\texttt{enc4L\_ch8\_unet} & 1.9M & 0.415 & 432.9 & 2397 & 4335 \\
\texttt{enc8L\_ch8\_unet} & 1.9M & 0.415 & 435.8 & 2374 & 2652 \\
\texttt{enc1L\_ch16\_unet} & 1.9M & 0.415 & 442.2 & 2414 & 3826 \\
\texttt{enc2L\_ch16\_unet} & 1.9M & 0.415 & 444.1 & 2356 & 3406 \\
\texttt{enc4L\_ch16\_unet} & 1.9M & 0.415 & 448.1 & 2441 & 4976 \\
\texttt{enc8L\_ch16\_unet} & 1.9M & 0.415 & 455.3 & 2521 & 3116 \\
\texttt{enc1L\_ch48\_unet} & 1.9M & 0.415 & 487.1 & 2337 & 3240 \\
\texttt{enc2L\_ch48\_unet} & 2.0M & 0.415 & 498.9 & 3444 & 6529 \\
\texttt{enc4L\_ch48\_unet} & 2.0M & 0.415 & 523.4 & 2790 & 3519 \\
\texttt{enc8L\_ch48\_unet} & 2.0M & 0.415 & 569.1 & 4817 & 7960 \\
\texttt{enc1L\_ch96\_unet} & 2.0M & 0.561 & 554.5 & 5209 & 6144 \\
\texttt{enc2L\_ch96\_unet} & 2.0M & 0.561 & 591.1 & 5959 & 7060 \\
\texttt{enc4L\_ch96\_unet} & 2.0M & 0.561 & 676.6 & 5889 & 7053 \\
\texttt{enc8L\_ch96\_unet} & 2.1M & 0.561 & 833.9 & 7147 & 8067 \\
\bottomrule
\end{tabular*}
\caption{\textbf{Inference cost per architectural variant.} Empirically measured peak activation memory (fp32, single forward pass), FLOPs, and CPU latency (median and 95th percentile of 20 runs after warmup) on the reference machine (Apple M3, PyTorch CPU backend pinned to 4 threads) for one full-resolution detector triplet ($3{\times}1023{\times}1534$, 1 batch).}
\label{tab:abl_inference_cost_all}
\end{table*}
\endgroup

\end{document}